\documentclass[10pt,twocolumn,letterpaper]{article}

\usepackage[pagenumbers]{cvpr}   

\usepackage{cuted} 
\usepackage{stfloats} 

\usepackage{currfile} 

\usepackage{caption} 

\usepackage{booktabs,tabularx,array}
\usepackage{pifont}

\definecolor{cvprblue}{rgb}{0.21,0.49,0.74}
\usepackage[pagebackref,breaklinks,colorlinks,allcolors=cvprblue]{hyperref}

\def\confName{CVPR}
\def\confYear{2027}

\title{PhyRef: Referring to Interactive Objects Following Specific Physics Laws in Videos}

\author{
Zhimo Li\textsuperscript{1},
Zongjian Wu\textsuperscript{1},
Lei Zhang\textsuperscript{1,}\thanks{Corresponding author.}\\
\textsuperscript{1}School of Microelectronics and Communication Engineering, Chongqing University\\
Chongqing 400044, China\\
{\ttfamily\small \{202512131188, zongjianwu\}@stu.cqu.edu.cn}\\
{\ttfamily\small leizhang@cqu.edu.cn}
}

\begin{document}
\setcounter{footnote}{1}
\maketitle

\begin{abstract}
Referring video object segmentation (RVOS) aims to segment objects in videos based on a referring expression.
Although recent benchmarks cover referring cues ranging from appearance and motion to state changes, interaction roles, and temporal order, they pay limited attention to identify or refer objects in videos complying with specific physical effects.
To address this gap, we introduce \textbf{PhyRef}, an RVOS benchmark referring to interactive objects following specific physical laws such as collisions, elastic recoil, and buoyancy, etc.
In evaluation, since all-frame J\&F may reward persistently empty predictions, whereas target-present J\&F overlooks false positives in target-absent scenarios, we introduce Localization-Guided J\&F (LG-J\&F) metric, which assigns each correct empty mask the target-present score.
Finally, to address the difficulty faced by Multimodal Large Language Models (MLLMs) in interpreting and identifying objects with specific physical interactions, we propose Patchwise Temporal-Mean Reference (PTMR), a training-free inference strategy.
PTMR constructs a visual reference by blending patch features with per-location temporal means and contrasts the MLLM’s predictions under the original and reference representations at each generation step.
Experiments on PhyRef show that PTMR enhances MLLMs’ understanding of physical interactions and improves their RVOS performance, paving the way for further research on Physics-centric RVOS.
\end{abstract}

\begin{figure}[!t]
  \centering
  \includegraphics[trim=33bp 26.25bp 41.75bp 29bp,clip,width=\linewidth]{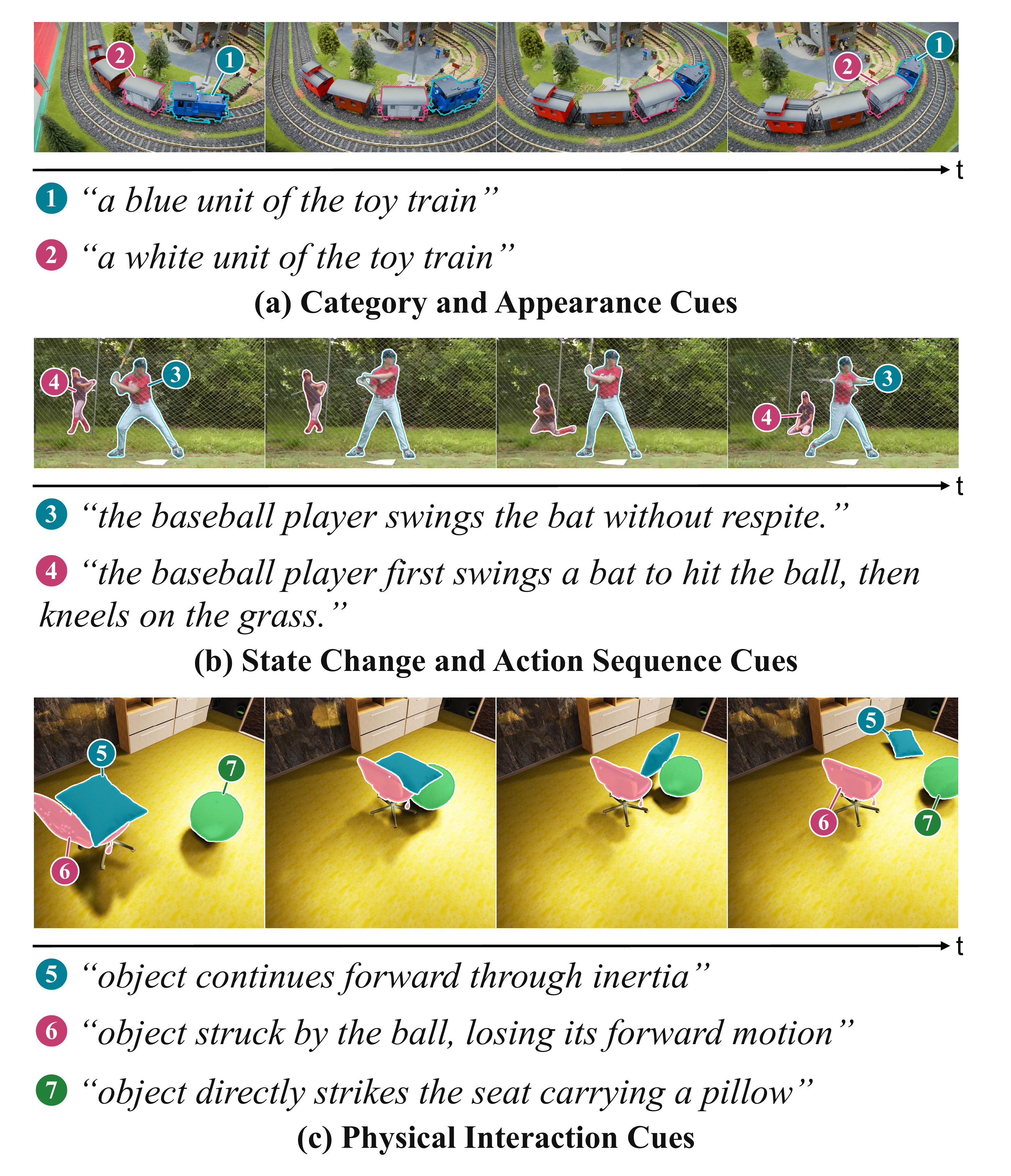}
  \caption{\textbf{Examples of common and physical referring cues.}
  In each row, matching circled numbers link each phrase to its target mask in the first and last frames shown.
  \textbf{(a)} Color distinguishes the toy train's blue unit~\ding{172} from its white unit~\ding{173}.
  \textbf{(b)} One baseball player~\ding{174} keeps swinging the bat, while the other~\ding{175} swings and then kneels on the grass.
  \textbf{(c)} The ball~\ding{178} strikes the moving seat~\ding{177}. The seat slows on impact, while the pillow~\ding{176} continues forward through inertia.}
  \label{fig:task-examples}
\end{figure}

\begin{table*}[t]
\centering
\caption{\textbf{Comparison of existing RVOS datasets and PhyRef.} PhyRef uses physical cues to distinguish the referred objects from other participants in the same physical interaction. Compared with most other datasets in the table, PhyRef has longer expressions on average, more annotated object instances, and a higher proportion of multi-target expressions.}
\label{tab:dataset-comparison}
\footnotesize
\setlength{\tabcolsep}{1pt}
\renewcommand{\arraystretch}{1.0}
\providecommand{\pfmatrixyes}{\includegraphics[height=1.18ex]{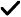}}
\newcolumntype{P}[1]{>{\centering\arraybackslash}p{#1}}
\begin{tabularx}{\textwidth}{@{}l P{33pt} P{39pt} P{29pt} P{34pt} P{40pt}
    P{40pt} *{2}{>{\centering\arraybackslash}X}
    P{38pt} *{2}{>{\centering\arraybackslash}X}@{}}
\toprule
 & \multicolumn{5}{c}{\textbf{Dataset statistics}} & \multicolumn{6}{c}{\textbf{Referring cues in the annotation protocol}} \\
\cmidrule(lr){2-6}\cmidrule(lr){7-12}
 & Video & Referring & Avg. & Object & Multi-target & Category or & Motion & State & Interaction & Temporal & Physical \\
\textbf{Dataset} & clips & expressions & words & instances & (\%) & appearance & patterns & changes & roles & order & cues \\
\midrule
Refer-YouTube-VOS~\cite{seo2020urvos} & 3,978 & 15,009 & 10.0 & 7,451 & 0.00 & \pfmatrixyes{} & \pfmatrixyes{} & & & & \\
Ref-DAVIS17~\cite{khoreva2018video} & 90 & 820 & 6.2 & 205 & 0.00 & \pfmatrixyes{} & \pfmatrixyes{} & & & & \\
ReVOS~\cite{yan2024visa} & 998 & 20,071 & 11.5 & 3,555 & 10.18 & \pfmatrixyes{} & \pfmatrixyes{} & & & & \\
A2D-Sentences~\cite{gavrilyuk2018actor} & 3,782 & 6,656 & 6.9 & 4,825 & 0.00 & \pfmatrixyes{} & \pfmatrixyes{} & & & & \\
ReasonVOS~\cite{bai2024one} & 91 & 458 & 14.1 & 105 & 0.00 & \pfmatrixyes{} & \pfmatrixyes{} & & & & \\
ViCaS~\cite{athar2025vicas} & 20,416 & 59,436 & 13.3 & 65,588 & 7.15 & \pfmatrixyes{} & \pfmatrixyes{} & & & & \\
MeViS v2~\cite{ding2025mevis} & 2,006 & 33,072 & 7.0 & 8,171 & 24.27 & \pfmatrixyes{} & \pfmatrixyes{} & & & & \\
InterRVOS-127K~\cite{jin2026interrvos} & 8,738 & 127,236 & 14.1 & 35,247 & 7.58 & \pfmatrixyes{} & \pfmatrixyes{} & & \pfmatrixyes{} & & \\
GroundMoRe~\cite{deng2025motion} & 1,715 & 7,577 & 12.9 & 3,942 & 0.04 & \pfmatrixyes{} & \pfmatrixyes{} & & \pfmatrixyes{} & \pfmatrixyes{} & \\
Long-RVOS~\cite{liang2026long} & 2,193 & 24,689 & 14.8 & 6,703 & 0.00 & \pfmatrixyes{} & \pfmatrixyes{} & \pfmatrixyes{} & \pfmatrixyes{} & & \\
\midrule
\textbf{PhyRef (Ours)} & 14,010 & 23,318 & 26.3 & 30,494 & 18.44 & \pfmatrixyes{} & \pfmatrixyes{} & \pfmatrixyes{} & \pfmatrixyes{} & \pfmatrixyes{} & \pfmatrixyes{} \\
\bottomrule
\end{tabularx}
\end{table*}

\section{Introduction}
\label{sec:intro}

Referring video object segmentation (RVOS) aims to segment the objects in a video that correspond to a given referring expression.
Previous studies have focused on grounding descriptions ranging from the appearance and actions of individual objects~\cite{bellver2023closer,botach2022end,gavrilyuk2018actor,khoreva2018video,miao2024temporally,seo2020urvos,wu2023onlinerefer,wu2022language} to the shared motion of multiple objects~\cite{ding2023mevis,ding2025mevis,liang2025referdino,pan2025semantic}. Recent benchmarks~\cite{deng2025motion,jin2026interrvos,liang2026long} have extended the scope of referring expressions to include changes of state, interaction roles, and the order of events.
These developments reflect a growing emphasis on the temporal structure of events, as differences in the timing or sequence of actions can distinguish participants whose behavior is otherwise similar. 

However, these benchmarks pay less attention to referring cues in specific physics laws, which describe physical interactions and their effects on objects.
In the Ref-DAVIS17~\cite{khoreva2018video} example in Fig.~\ref{fig:task-examples}(a), color alone distinguishes the two units of a toy train: one is blue and the other is white.
Referring expressions can also distinguish people or animals by the sequence of actions they perform, as in the Long-RVOS~\cite{liang2026long} example in Fig.~\ref{fig:task-examples}(b), where both players swing a bat but only one then kneels on the grass.
In contrast, referring expressions for physical interactions often need to go beyond appearance and action to describe the underlying cause.
As shown in Fig.~\ref{fig:task-examples}(c), the expressions identify the ball by the impact it delivers to the seat and distinguish the seat from the pillow by their responses to that impact.
Although the seat and pillow initially move together, we can select the seat when the expression describes slowing on impact and the pillow when it describes continued motion through inertia. 

To systematically evaluate RVOS models on such expressions across a range of physical events, we present \textbf{PhyRef}, an RVOS benchmark of 14,010 videos with verified target annotations for 23,318 referring expressions.
Existing benchmarks distinguish targets mainly by category, appearance, or motion patterns~\cite{athar2025vicas,bai2024one,gavrilyuk2018actor,khoreva2018video,seo2020urvos,yan2024visa}.
For example, MeViS v2~\cite{ding2025mevis} uses motion patterns to distinguish objects of similar appearance or to identify several objects that move alike.
Beyond these cues, InterRVOS-127K~\cite{jin2026interrvos} introduces interaction roles as an additional referring cue.
Long-RVOS~\cite{liang2026long} and GroundMoRe~\cite{deng2025motion} also use interaction roles and further incorporate state changes and event order, respectively.
Compared with the other benchmarks in Table~\ref{tab:dataset-comparison}, PhyRef uses descriptions of physical interactions as its primary referring cues to distinguish participants by the changes they cause or undergo, enabling evaluation of whether a model identifies the intended participant or all objects that share the specified outcome, and it has the longest expressions on average and the second-highest proportion of multi-target expressions.

Furthermore, a PhyRef video may begin before the referred object appears or continue after it disappears, and we retain these target-absent frames in PhyRef because they can still capture how other objects respond to the same physical interaction.
The conventional all-frame J\&F metric gives full credit for each correct empty mask, so an always-empty prediction can score highly if the target is absent for most video frames.
Although target-present J\&F gives this prediction a zero score since it averages region overlap and boundary accuracy only over frames containing a referred object, it does not reward correct predictions for target absence.
Two methods with identical predictions on target-present frames therefore receive the same score, even if one correctly predicts empty masks after the target disappears and the other continues to segment another participant.
To account for both situations, we introduce Localization-Guided J\&F (i.e., LG-J\&F) and report it alongside all-frame J\&F.
LG-J\&F uses target-present J\&F as its starting score and penalizes false positives when no referred object is visible.

To improve the physical event understanding of MLLMs, we propose \textbf{Patchwise Temporal-Mean Reference (PTMR)}, a training-free inference strategy that constructs a reference representation from video features. In the RVOS pipeline, MLLMs provide bounding boxes to guide video segmentation.
Our key insight is that MLLMs frequently produce contradictory descriptions or select the object with the opposite behavior due to the video features lack sufficient temporal information. That is, using fewer input frames or a weaker cross-frame video encoder leads a degradation in understanding complex and long scenes.
To improve MLLMs without additional training costs, PTMR uses the difference between the response distributions elicited by the original and reference video features for the same physical referring query to correct the video interpretation by MLLMs at inference time, thereby achieving a performance gain on PhyRef.

Our main contributions are summarized as follows:
\begin{itemize}
    \item \textbf{PhyRef benchmark.} We propose PhyRef, an RVOS benchmark with complex visual and physical interaction scenarios, pushing RVOS towards physics-centric referring video object segmentation (P-RVOS).
    \item \textbf{Localization-Guided J\&F Metric.} We introduce a full-video RVOS metric that evaluates how well a model segments visible targets and avoids false positives when they are absent.
    \item \textbf{Patchwise Temporal-Mean Reference (PTMR).} We propose a training-free inference strategy that improves physical events understanding by contrasting the response distributions produced by an MLLM between the original and reference video features.
\end{itemize}

\section{Related Works}
\label{sec:related-work}

\subsection{Conventional RVOS Benchmarks}
\label{sec:rvos-benchmarks}

Resolving a referring expression in a video requires distinguishing the target from other objects that could match the description.
A2D-Sentences~\cite{gavrilyuk2018actor} uses actor and action descriptions, while Ref-DAVIS17~\cite{khoreva2018video} and Refer-YouTube-VOS~\cite{seo2020urvos} use object descriptions.
Bellver et al.~\cite{bellver2023closer} found that category alone identified many targets in their DAVIS and A2D samples.
MeViS~\cite{ding2023mevis} and MeViS v2~\cite{ding2025mevis} use motion to distinguish similar-looking objects or identify groups that move alike, while Long-RVOS~\cite{liang2026long} uses action timing.
ReVOS~\cite{yan2024visa} includes explicit descriptions and implicit queries, ReasonVOS~\cite{bai2024one} includes reasoning instructions for individual objects, and ViCaS~\cite{athar2025vicas} covers both individuals and groups.
InterRVOS-127K~\cite{jin2026interrvos} distinguishes actors from the targets of their actions, while GroundMoRe~\cite{deng2025motion} uses motion and event order.
Yet expressions about animal behavior and human interaction often emphasize motion and action timing over physical effects.
We therefore introduce \textbf{PhyRef}, a benchmark that evaluates whether models can identify and segment interactive objects following specific physics laws in physical interactions from videos, thereby advancing this new topic of physical RVOS.

\subsection{RVOS Methods}
\label{sec:rvos-methods}

Early RVOS methods~\cite{ding2022language,gavrilyuk2018actor} combine language and video features to segment targets.
MTTR~\cite{botach2022end} and ReferFormer~\cite{wu2022language} predict masks with object queries, while ReferDINO~\cite{liang2025referdino} locates targets with a pretrained detector.
To track targets across frames, URVOS~\cite{seo2020urvos} and HTR~\cite{miao2024temporally} propagate masks, OnlineRefer~\cite{wu2023onlinerefer} propagates queries, and SSA~\cite{pan2025semantic} refines predictions using object trajectories.
SAMWISE~\cite{cuttano2025samwise} uses temporal modeling to segment targets described by their motion.
VISA~\cite{yan2024visa}, VideoLISA~\cite{bai2024one}, Sa2VA~\cite{yuan2025sa2va}, and GLUS~\cite{lin2025glus} use multimodal language models to infer implicit targets from video context.
MAViS~\cite{peng2026mavis} and Refer-Agent~\cite{Jiang_2026_CVPR} predict boxes in selected frames to guide SAM~2~\cite{ravi2025sam} without training.
When interpreting physical interactions, MLLMs often struggle to link changes in motion or state across frames to the objects that cause or undergo them.
We introduce PTMR to give temporal evidence greater weight in target identification without additional training.

\begin{figure}[!t]
  \centering
  \includegraphics[width=\columnwidth]{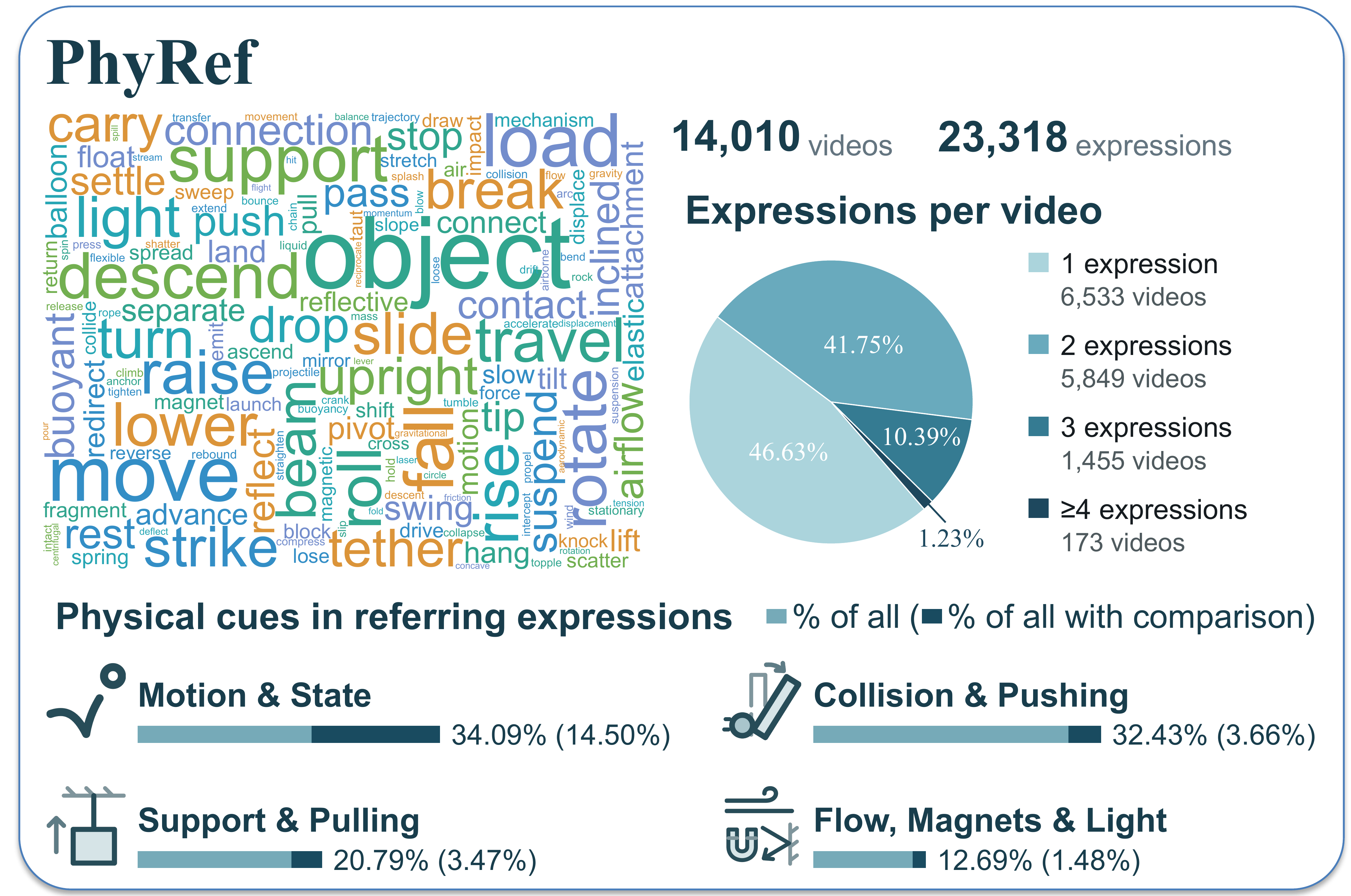}
  \caption{\textbf{PhyRef dataset statistics.}
  The word cloud shows frequent terms in the 23,318 referring expressions.
  The pie chart gives the percentages of the 14,010 videos with one, two, three, and four or more expressions.
  Each bar shows the share of all expressions that use a given primary cue.
  The dark segment and the value in parentheses show the share of all expressions that both use that cue and compare objects.}
  \label{fig:dataset-statistics}
\end{figure}

\begin{figure*}[t]
  \centering
  \includegraphics[width=\textwidth]{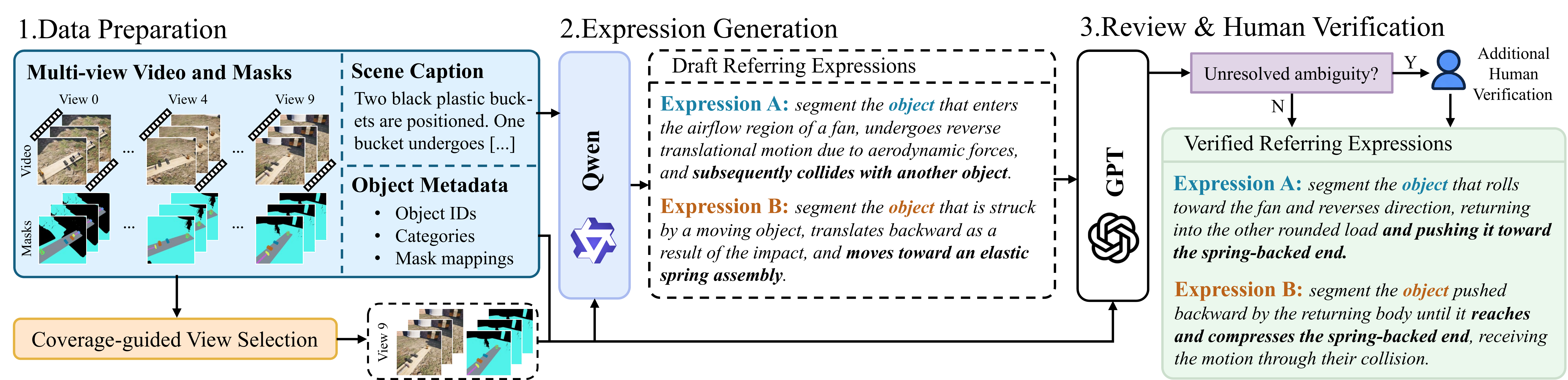}
  \caption{\textbf{Annotation pipeline for PhyRef.}
  Qwen drafts expressions and proposes target objects from scene captions and object metadata.
  GPT checks the drafts against video frames and labeled instance masks from the selected view.
  Ambiguous cases receive human review.
  Matching colors link each draft to its verified version.
  In Expression~B, the draft describes a struck object moving toward a spring.
  The bold phrase in the verified expression specifies that the object reaches and compresses the spring-backed end.}
  \label{fig:annotation-pipeline}
\end{figure*}

\section{Proposed Benchmark: PhyRef}
\label{sec:dataset}

As shown in Fig.~\ref{fig:dataset-statistics}, PhyRef contains 23,318 referring expressions across 14,010 videos.
Each expression identifies one or more objects by the physical effects they cause or experience.
The annotation provides one target mask per frame.
For a group of objects, the target mask is the union of their individual masks.

\subsection{Construction Pipeline}
\label{sec:dataset-construction}

To pair each referring expression with its target mask sequence, we propose the three-step semi-automated annotation pipeline shown in Fig.~\ref{fig:annotation-pipeline}.

\noindent\textbf{Data preparation.}
PhyRef uses the multiview videos and instance masks from PhysInOne~\cite{zhou2026physinone}.
For each scene, we first apply Coverage-guided View Selection to choose a single camera view for annotation.
Specifically, the instance masks show which objects are visible in each frame of each candidate view.
We compare the views across the full video, favoring the view that shows a wider range of object categories and keeps individual objects visible for longer.
For example, in the scene illustrated in Fig.~\ref{fig:annotation-pipeline}, the selected view shows both the object that delivers the impact and what happens to the object it strikes.
Once we have selected a view, we extract frames from it at regular intervals and retain the corresponding instance masks for visual review.

\noindent\textbf{Expression generation.}
We provide Qwen3.8-Flash with videos from selected viewpoints, instance masks, scene captions, and object metadata.
The object metadata contains the ID associated with each instance mask.
The model first breaks the caption into descriptions of how individual objects participate in the physical event and uses these descriptions to draft referring expressions.
For each expression, it then lists the IDs of the matching objects, linking the expression to their instance masks.
In Fig.~\ref{fig:annotation-pipeline}, for example, Expression~A identifies the object that the fan blows back into another object.
Expression B identifies the object struck by A’s target and describes its subsequent motion toward a spring.
When several objects play the same role and match the description, the model writes a single plural expression for the group.

\noindent\textbf{Review and human verification.}
To correct potential annotation errors in Qwen's drafts, we ask GPT to review each referring expression and its proposed target IDs.
GPT first checks the expression against the extracted video frames, corrects inaccuracies, and then uses the ID-labeled masks to verify which objects match the expression, removing incorrect IDs and adding missing ones.
In Fig.~\ref{fig:annotation-pipeline}, the revision to Expression~A adds what happens after the collision: the returning object pushes the other object toward the spring-backed end.
The draft of Expression~B says that the struck object moves toward the spring; the revision specifies that it reaches and compresses the spring-backed end.
If ambiguity remains after GPT's review, we examine the full video and ID-labeled masks, vote on which target IDs match the expression, and correct or add descriptive details as needed.
We also add expressions and target IDs for overlooked objects whose roles in the event warrant separate descriptions.

\subsection{Benchmark Characteristics}
\label{sec:dataset-characteristics}

PhyRef contains 23,318 referring expressions across 14,010 videos, with 30,494 referred object instances.
Its expressions use physical cues to distinguish participants by their roles in an event, compare their responses, or identify several objects that share an outcome.

\begin{figure*}[!t]
  \centering
  \includegraphics[width=\textwidth]{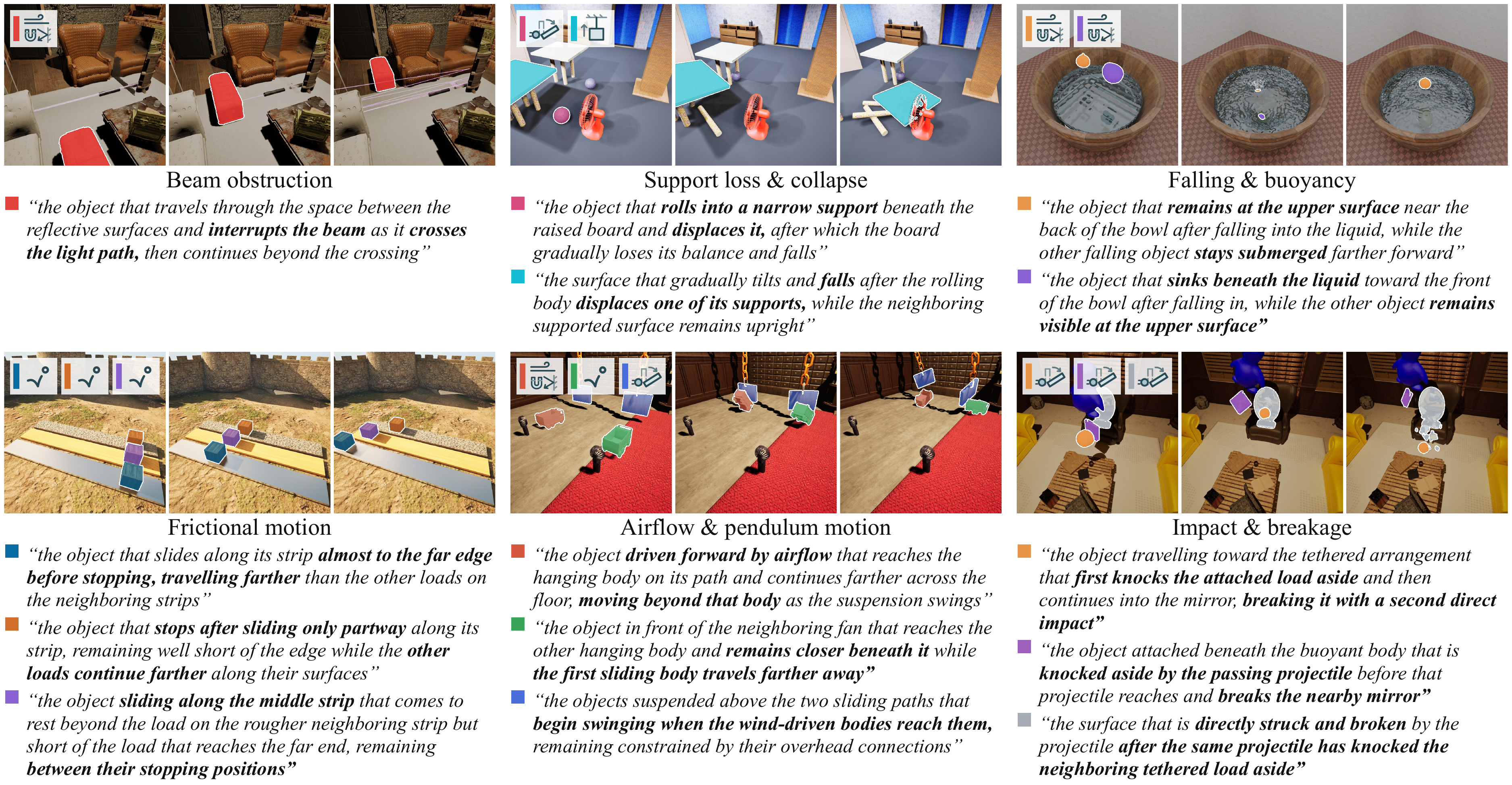}
  \caption{\textbf{Examples of PhyRef.}
  The six scenes show how expressions identify targets by physical effects, from blocking a light beam to falling after a support gives way.
  Matching colors link each expression to its target masks.
  Bold text highlights the words that distinguish the target.
  The icons in the first frame of each scene indicate the primary cue for each expression.}
  \label{fig:physical-condition-examples}
\end{figure*}

\noindent\textbf{Physical cues in referring expressions.}
We group expressions by the main physical cue they use to identify the target, as shown in Fig.~\ref{fig:dataset-statistics}.
\emph{Motion \& State} (34.09\%) describes changes in an object's own motion or state.
\emph{Collision \& Pushing} (32.43\%) identifies objects through contact and its effects, while \emph{Support \& Pulling} (20.79\%) describes how objects support or pull one another, or what happens when support is lost.
\emph{Flow, Magnets \& Light} (12.69\%) includes objects carried by a current, drawn toward a magnet, or blocking a light beam.
A single video can support expressions from several of these groups.
In the airflow and pendulum scene in Fig.~\ref{fig:physical-condition-examples}, one expression identifies a load by the airflow that drives it past a hanging object, while another identifies the hanging objects by their swing after impact.

\noindent\textbf{Different roles in the same event.}
Within a single physical event, one expression can identify the object that causes a change, while another identifies the object that undergoes it.
In PhyRef, 7,477 videos (53.4\%) contain at least two referring expressions.
In the impact and breakage scene in Fig.~\ref{fig:physical-condition-examples}, three expressions refer to three different participants.
The first identifies the projectile that knocks a suspended load aside and then breaks a mirror.
The second identifies the load that is knocked aside, and the third identifies the mirror that breaks.

\noindent\textbf{Different responses to the same event.}
Even when objects play similar roles in a physical event, a referring expression can distinguish them by comparing how they respond.
In the friction scene in Fig.~\ref{fig:physical-condition-examples}, all three loads slide and come to rest.
The distance each travels distinguishes the load that slides farthest, the one that slides the shortest distance, and the one that stops between them.
The buoyancy scene shows a difference in outcome: both objects fall into the same liquid, but one stays at the surface while the other sinks.
Across the four physical cue groups, 5,388 expressions (23.1\%) use a comparison between objects.

\noindent\textbf{Shared outcomes and multiple targets.}
A single expression can refer to all objects that share a physical outcome.
Of the 23,318 expressions in PhyRef, 19,017 refer to one object and 4,301 (18.44\%) refer to two or more.
In multi-target expressions, the targets can belong to different object categories.
For example, a cup, a book, and a pen form one target group because the rotating disc carries all three, while two loose objects move across the surrounding tabletop.
A shared outcome can also identify a subset of objects from the same category.
In a scene with four balls and a rotating bowl, one expression refers to the two balls that remain inside the bowl.
The ball that leaves the rim and the ball that lands directly on the table are identified separately.

\subsection{Proposed Evaluation Metrics}
\label{sec:evaluation-metrics}
\begin{figure}[tbp]
    \centering
    \includegraphics[width=\linewidth]{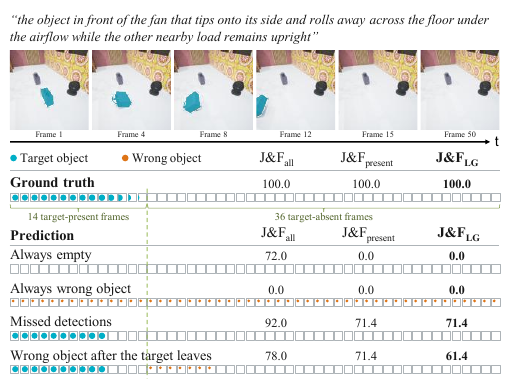}
    \caption{\textbf{Localization-Guided J\&F Metric on PhyRef.}
    The target container tips over and rolls out of view after frame 14 (dashed line).
    Each square represents one frame of the ground truth or an illustrative prediction. Cyan marks the target, orange marks the wrong object, and an empty square denotes an empty mask.
    In the last row, the prediction marks the wrong object for seven frames after the target leaves.}
    \label{fig:evaluation-metrics}
\end{figure}

For each referring expression in RVOS, let $\mathrm{J\&F}_t$ denote the mean of region IoU and boundary F-score in frame $t$, expressed on a 0--100 scale.
For expressions with multiple targets, frame-level J\&F compares the union of the predicted masks with the union of the ground-truth target masks.
Conventional all-frame J\&F averages these scores over all $T$ evaluated frames.
\begin{equation}
\mathrm{J\&F}_{\mathrm{all}}
=\frac{1}{T}\sum_{t=1}^{T}\mathrm{J\&F}_t.
\label{eq:jf-all}
\end{equation}

In PhyRef, however, a video may continue after the referred object disappears.
All-frame J\&F gives full credit for each correctly predicted empty mask, even if the model never locates the target.
In Fig.~\ref{fig:evaluation-metrics}, the target rolls out of view after frame 14 of a 50-frame video.
A prediction that remains empty throughout therefore earns an all-frame J\&F of 72.0 from the remaining 36 frames.

\begin{figure*}[!t]
  \centering
  \includegraphics[width=\textwidth]{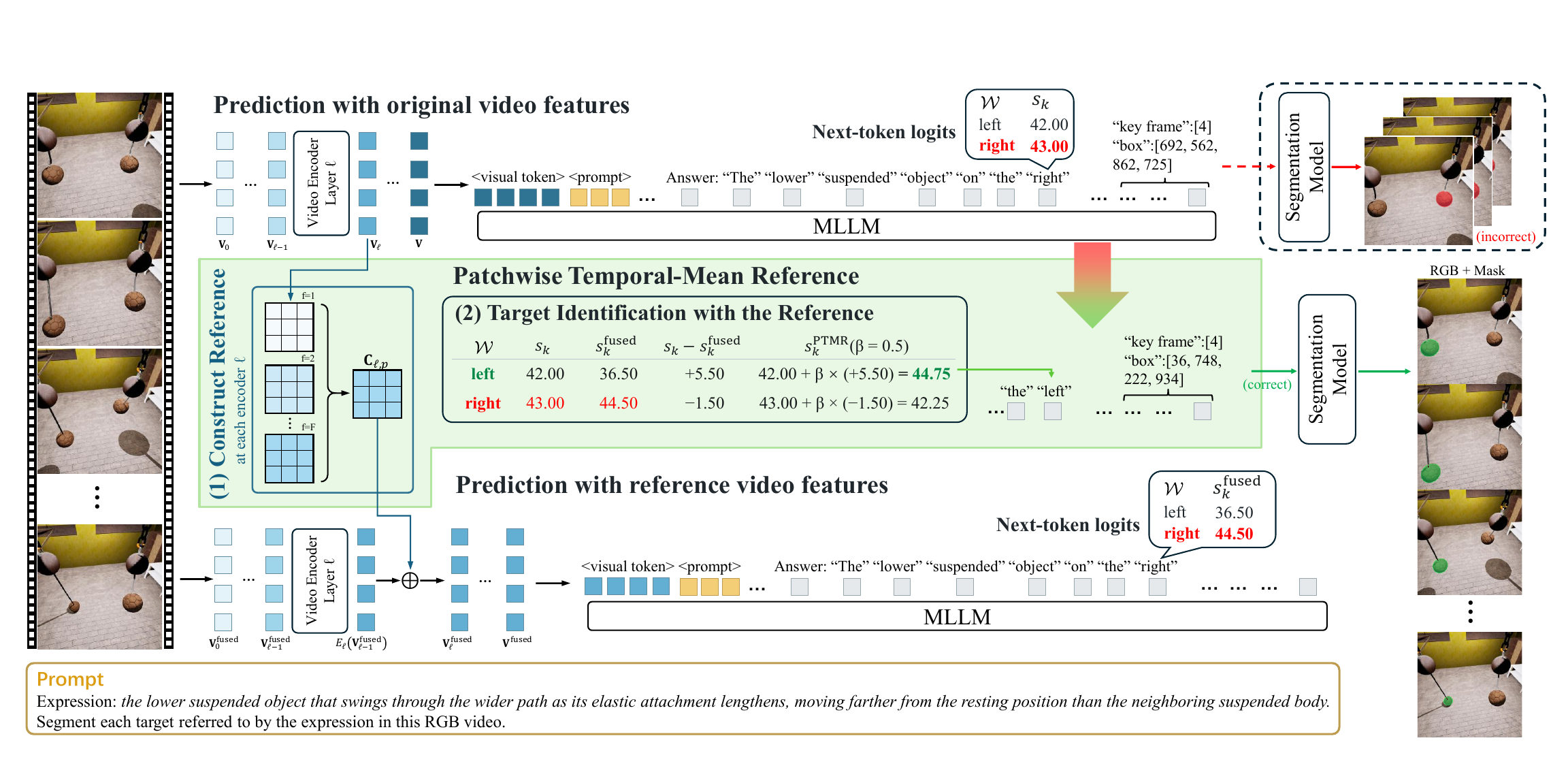}
  \caption{\textbf{Overview of Patchwise Temporal-Mean Reference (PTMR) for Physics-centric Referring Video Object Segmentation (P-RVOS).}
  At each encoder layer, the reference branch blends its patch features with the cross-frame means of the original features at the same spatial positions.
  Given the same prefix from the baseline description, the score adjustment shifts the preferred token from \emph{right} to \emph{left}.
  The baseline segments the right ball (red), and PTMR segments the left ball (green), which swings farther.}
  \label{fig:ptmr-method}
\end{figure*}

Target-present J\&F excludes target-absent frames by averaging the frame scores over $\mathcal T_{\mathrm{present}}$, i.e., the set of frames in which at least one referred object is visible.
\begin{equation}
\mathrm{J\&F}_{\mathrm{present}}
=\frac{1}{|\mathcal T_{\mathrm{present}}|}
\sum_{t\in\mathcal T_{\mathrm{present}}}\mathrm{J\&F}_t.
\label{eq:jf-present}
\end{equation}

Although target-present J\&F gives the always-empty prediction a zero score, it does not penalize a model for marking the wrong object after the target leaves.
To account for both limitations, we introduce \emph{Localization-Guided J\&F} (LG-J\&F).
Let $N_{\mathrm{fp}}$ be the number of frames in which no referred object is visible but the model predicts a nonempty mask.
LG-J\&F takes target-present J\&F as its starting score and reduces it in proportion to the fraction of all evaluated frames with such false positives.
\begin{equation}
\mathrm{J\&F}_{\mathrm{LG}}
=\mathrm{J\&F}_{\mathrm{present}}
\left(1-\frac{N_{\mathrm{fp}}}{T}\right).
\label{eq:jf-lg}
\end{equation}
We compute LG-J\&F for each referring expression and report the mean across expressions.

The last two predictions in Fig.~\ref{fig:evaluation-metrics} both correctly segment the target in 10 of its 14 visible frames and miss it in the remaining four, giving both a target-present J\&F of 71.4.
The \emph{Missed detections} prediction returns empty masks in all 36 frames after the target disappears, so its LG-J\&F remains 71.4.
The last prediction marks the wrong object in seven of those frames.
Since the seven false-positive frames account for 14\% of the 50-frame video, its LG-J\&F falls by 10.0 points, from 71.4 to 61.4.

\section{Proposed Patchwise Temporal-Mean Reference}
\label{sec:method}

Given a video and a referring expression, our training-free RVOS pipeline predicts a binary mask of the referred objects in each frame.
The MLLM uses the expression and uniformly sampled frames to identify each target, select an anchor frame in which it is clearly visible, and predict its bounding box in that frame.
The segmentation model initializes a mask from each predicted box and propagates it forward and backward from the anchor frame.

We integrate Patchwise Temporal-Mean Reference (PTMR) into MLLMs, which generate the target descriptions and temporal evidence used for box grounding by contrasting its next-token scores under the original and reference video representations as shown in Fig.~\ref{fig:ptmr-method}.

\subsection{Formulation}
\label{sec:ptmr-reference}

Let \(\mathbf{V}_0\) denote the patch embeddings of the sampled video and \(\mathbf{V}_\ell=E_\ell(\mathbf{V}_{\ell-1})\) the output of encoder block \(E_\ell\) in the original branch.
We use \(f\) to index the \(F\) frame groups in the encoder grid and \(p\) to index spatial patch positions.
At each layer \(\ell\), we compute a cross-frame mean feature for each position \(p\) by averaging the original patch features at that position:
\begin{equation}
  \mathbf{C}_{\ell,p}
  = \frac{1}{F}\sum_{f=1}^{F}\mathbf{V}_{\ell,f,p}.
  \label{eq:ptmr-cross-frame-mean}
\end{equation}

The reference branch starts from the same patch embeddings, \(\mathbf{V}^{\mathrm{fused}}_0=\mathbf{V}_0\).
At each layer, the encoder block first processes the fused features from the preceding layer.
We then combine its output at each position \((f,p)\) with the cross-frame mean from the corresponding layer and spatial position of the original branch:
\begin{equation}
  \mathbf{V}^{\mathrm{fused}}_{\ell,f,p}
  = (1-\alpha)\bigl[E_\ell(\mathbf{V}^{\mathrm{fused}}_{\ell-1})\bigr]_{f,p}
  + \alpha\,\mathbf{C}_{\ell,p}.
  \label{eq:ptmr-fused-features}
\end{equation}
We set \(\alpha=0.25\) throughout the encoder.
At a given spatial position \(p\), all frame groups receive the same cross-frame feature \(\mathbf{C}_{\ell,p}\).
The resulting fused features are fed into the next encoder block.

\subsection{Target Identification with the Reference}
\label{sec:ptmr-identification}

At generation step \(k\), both branches use the same identification prompt \(q\), containing the referring expression and the same sequence of previously generated tokens \(y_{<k}=(y_1,\ldots,y_{k-1})\).
Let \(\mathbf{s}_k\) and \(\mathbf{s}_k^{\mathrm{fused}}\) denote the next-token logit vectors computed from the original and reference video representations, respectively:
\begin{equation}
  \begin{aligned}
    \mathbf{s}_k &= g_\theta(\mathbf{V},q,y_{<k}),\\
    \mathbf{s}_k^{\mathrm{fused}} &= g_\theta(\mathbf{V}^{\mathrm{fused}},q,y_{<k}),
  \end{aligned}
  \label{eq:ptmr-next-token-scores}
\end{equation}
where \(g_\theta\) returns a vector of logits. 

PTMR adjusts the original logits using the difference between the two score vectors:
\begin{equation}
  \mathbf{s}_k^{\mathrm{PTMR}}
  = \mathbf{s}_k + \beta\bigl(\mathbf{s}_k-\mathbf{s}_k^{\mathrm{fused}}\bigr),
  \label{eq:ptmr-score-adjustment}
\end{equation}
with \(\beta=0.5\) at every step.
This adjustment raises a token’s score when its original logit exceeds its reference logit and lowers it, otherwise. 
We select the next token by greedy decoding,
\begin{equation}
  y_k=\arg\max_{w\in\mathcal{W}}\mathbf{s}_k^{\mathrm{PTMR}}[w],
  \label{eq:ptmr-token-selection}
\end{equation}
and append \(y_k\) to the shared prefix used by both branches at the next step.
Repeating this procedure generates a single response containing a description, supporting temporal evidence, and an anchor frame for each identified target.

\section{Experiments}
\label{sec:experiments}

To evaluate the PhyRef benchmark and the proposed PTMR strategy, we test nine MLLM backbones in a common RVOS pipeline, including Qwen3-VL-8B and Qwen3-VL-4B-Instruct~\cite{bai2025qwen3}, Qwen2.5-VL-7B-Instruct~\cite{bai2025qwen25vltechnicalreport}, Ovis2.5-9B~\cite{lu2025ovis2}, InternVL3.5-8B~\cite{wang2025internvl3}, LLaVA-OneVision-2-8B~\cite{an2026llava}, Gemma 4 E4B IT~\cite{team2026gemma}, GLM-4.6V-Flash~\cite{hong2025glm}, and MiniCPM-V 4.5~\cite{yu2026minicpm}.
We also evaluate five existing RVOS methods, namely Sa2VA-8B~\cite{yuan2025sa2va}, VISA~\cite{yan2024visa}, ReferDINO~\cite{liang2025referdino}, SAMWISE~\cite{cuttano2025samwise}, and MAViS~\cite{peng2026mavis}.
Furthermore, PTMR improves both J\&F\textsubscript{all} and J\&F\textsubscript{LG} for each of the four MLLMs evaluated with and without the reference, without additional training.

\subsection{Experimental Results}
\label{sec:baseline-results}

\noindent\textbf{Main results on segmentation accuracy measured by J\&F\textsubscript{all}.}
We evaluate 9 MLLMs on PhyRef using SAM2.1 Large~\cite{ravi2025sam} to segment the objects they locate.
As shown in Table~\ref{tab:phyref-mllm-baselines}, Qwen3-VL-8B and GLM-4.6V-Flash rank first and second in J\&F\textsubscript{all}, with scores of 52.40 and 52.32, respectively.
Both achieve a boundary F-score of 54.83, but Qwen3-VL-8B has a slightly higher region IoU of 49.98 compared with 49.81 for GLM-4.6V-Flash.
Within the Qwen3-VL family, the 8B model outperforms the 4B variant in both region overlap and boundary accuracy.
The 4B variant also surpasses the larger Qwen2.5-VL-7B-Instruct and InternVL3.5-8B in J\&F\textsubscript{all}.

\begin{table}[!t]
  \captionsetup{position=top}
  \centering
  \caption{\textbf{Evaluation of MLLM baselines on PhyRef.} Best results are in bold.}
  \label{tab:phyref-mllm-baselines}
  \footnotesize
  \setlength{\tabcolsep}{1.2pt}
  \begin{tabular*}{\columnwidth}{@{\extracolsep{\fill}}lccccc@{}}
    \toprule
      & \multicolumn{3}{c}{All frames} & & \\
    \cmidrule(lr){2-4}
    Method & J & F & J\&F & J\&F\textsubscript{present} & J\&F\textsubscript{LG} \\
    \midrule
    Qwen3-VL-8B~\cite{bai2025qwen3} & \textbf{49.98} & \textbf{54.83} & \textbf{52.40} & 50.53 & 50.25 \\
    Qwen3-VL-4B-Instruct~\cite{bai2025qwen3} & 42.67 & 47.33 & 45.00 & 42.96 & 42.63 \\
    Qwen2.5-VL-7B-Instruct~\cite{bai2025qwen25vltechnicalreport} & 37.67 & 42.48 & 40.08 & 37.92 & 37.62 \\
    Ovis2.5-9B~\cite{lu2025ovis2} & 46.65 & 52.20 & 49.42 & 48.03 & 47.68 \\
    InternVL3.5-8B~\cite{wang2025internvl3} & 32.03 & 37.55 & 34.79 & 32.79 & 32.57 \\
    LLaVA-OneVision-2-8B~\cite{an2026llava} & 35.87 & 41.13 & 38.50 & 35.44 & 34.99 \\
    Gemma 4 E4B IT~\cite{team2026gemma} & 40.17 & 45.16 & 42.67 & 40.72 & 40.44 \\
    GLM-4.6V-Flash (9B)~\cite{hong2025glm} & 49.81 & \textbf{54.83} & 52.32 & \textbf{51.12} & \textbf{50.80} \\
    MiniCPM-V 4.5~\cite{yu2026minicpm} & 21.98 & 28.09 & 25.04 & 23.54 & 23.21 \\
    \bottomrule
  \end{tabular*}
\end{table}

\noindent\textbf{Main results on J\&F\textsubscript{present} and J\&F\textsubscript{LG}.}
GLM-4.6V-Flash overtakes Qwen3-VL-8B~\cite{bai2025qwen3} on both J\&F\textsubscript{present} and J\&F\textsubscript{LG}, ranking first on both metrics in Table~\ref{tab:phyref-mllm-baselines}.
GLM-4.6V-Flash leads by 0.59 points in J\&F\textsubscript{present}, and its lead remains at 0.55 points in J\&F\textsubscript{LG}.
Moving from J\&F\textsubscript{all} to J\&F\textsubscript{LG} reduces GLM-4.6V-Flash's score by 1.52 points and Qwen3-VL-8B's by 2.15 points, suggesting that Qwen3-VL-8B benefits more from predicting empty masks when the target is absent, while GLM-4.6V-Flash is more reliable at locating the target and recognizing when it is out of view.
LLaVA-OneVision-2-8B shows the largest drop from J\&F\textsubscript{all} to J\&F\textsubscript{present} among the nine baselines, falling from 38.50 to 35.44.
Accounting for false positives during target absence lowers its J\&F\textsubscript{LG} by a further 0.45 points to 34.99.

\subsection{Evaluation of PTMR on PhyRef}
\label{sec:ptmr-results}

We evaluate PTMR on Qwen3-VL-8B~\cite{bai2025qwen3}, Ovis2.5-9B~\cite{lu2025ovis2}, InternVL3.5-8B~\cite{wang2025internvl3}, and LLaVA-OneVision-2-8B~\cite{an2026llava}.
As shown in Table~\ref{tab:phyref-ptmr}, PTMR improves J\&F\textsubscript{all}, J\&F\textsubscript{present}, and J\&F\textsubscript{LG} for all four models.
LLaVA-OneVision-2-8B benefits most, gaining 4.22 points in J\&F\textsubscript{all} and 6.08 points in J\&F\textsubscript{present}.
The larger gain in J\&F\textsubscript{present} shows that PTMR is particularly helpful when the model must locate the referred object.
Its J\&F\textsubscript{LG} gain remains at 5.75 points after accounting for masks predicted when the target is absent.
Qwen3-VL-8B achieves the highest scores with PTMR, reaching 54.59 in J\&F\textsubscript{all}, 53.10 in J\&F\textsubscript{present}, and 52.80 in J\&F\textsubscript{LG}.
Ovis2.5-9B and InternVL3.5-8B show smaller gains, but both improve in region overlap and boundary accuracy.
Across all four models, PTMR yields larger gains in boundary accuracy than in region overlap.
These results show that changing how the MLLM identifies the target can improve the final segmentation without additional training.

\begin{table}[!t]
  \captionsetup{position=top}
  \centering
  \caption{\textbf{Effect of PTMR on J\&F\textsubscript{all}, J\&F\textsubscript{present}, and J\&F\textsubscript{LG} for multiple MLLMs on PhyRef.} Best results are in bold.}
  \label{tab:phyref-ptmr}
  \footnotesize
  \setlength{\tabcolsep}{1.2pt}
  \begin{tabular*}{\columnwidth}{@{\extracolsep{\fill}}lccccc@{}}
    \toprule
      & \multicolumn{3}{c}{All frames} & & \\
    \cmidrule(lr){2-4}
    Method & J & F & J\&F & J\&F\textsubscript{present} & J\&F\textsubscript{LG} \\
    \midrule
    Qwen3-VL-8B & 49.98 & 54.83 & 52.40 & 50.53 & 50.25 \\
    Qwen3-VL-8B + PTMR & \textbf{52.08} & \textbf{57.10} & \textbf{54.59} & \textbf{53.10} & \textbf{52.80} \\
    \midrule
    Ovis2.5-9B & 46.65 & 52.20 & 49.42 & 48.03 & 47.68 \\
    Ovis2.5-9B + PTMR & 46.84 & 52.71 & 49.77 & 48.57 & 48.03 \\
    \midrule
    InternVL3.5-8B & 32.03 & 37.55 & 34.79 & 32.79 & 32.57 \\
    InternVL3.5-8B + PTMR & 32.84 & 38.56 & 35.70 & 33.58 & 33.33 \\
    \midrule
    LLaVA-OneVision-2-8B & 35.87 & 41.13 & 38.50 & 35.44 & 34.99 \\
    LLaVA-OneVision-2-8B + PTMR & 39.50 & 45.94 & 42.72 & 41.52 & 40.74 \\
    \bottomrule
  \end{tabular*}
\end{table}

\begin{table}[!t]
  \captionsetup{position=top}
  \centering
  \caption{\textbf{Comparison with existing RVOS methods on PhyRef.} Best results are in bold.}
  \label{tab:phyref-existing-methods}
  \footnotesize
  \setlength{\tabcolsep}{1.2pt}
  \begin{tabular*}{\columnwidth}{@{\extracolsep{\fill}}lccccc@{}}
    \toprule
      & \multicolumn{3}{c}{All frames} & & \\
    \cmidrule(lr){2-4}
    Method & J & F & J\&F & J\&F\textsubscript{present} & J\&F\textsubscript{LG} \\
    \midrule
    Sa2VA-8B~\cite{yuan2025sa2va} & 38.58 & 45.21 & 41.89 & 42.44 & 40.61 \\
    VISA~\cite{yan2024visa} & 24.14 & 29.15 & 26.65 & 26.78 & 26.16 \\
    ReferDINO~\cite{liang2025referdino} & 21.93 & 28.80 & 25.36 & 26.65 & 24.95 \\
    SAMWISE~\cite{cuttano2025samwise} & 22.15 & 26.94 & 24.54 & 24.01 & 23.16 \\
    MAViS~\cite{peng2026mavis} & 19.12 & 24.72 & 21.92 & 20.16 & 19.62 \\
    \midrule
    Ours & \textbf{52.08} & \textbf{57.10} & \textbf{54.59} & \textbf{53.10} & \textbf{52.80} \\
    \bottomrule
  \end{tabular*}
\end{table}

\subsection{Comparison with Existing RVOS Methods}
\label{sec:existing-method-results}

Table~\ref{tab:phyref-existing-methods} compares our pipeline with five existing RVOS methods on PhyRef.
Among these methods, Sa2VA-8B~\cite{yuan2025sa2va} and VISA~\cite{yan2024visa} rank first and second, respectively, on all three J\&F measures.
Our pipeline achieves a J\&F\textsubscript{all} of 54.59, exceeding Sa2VA-8B by 12.70 points.
The gain is larger in region IoU than in boundary F-score, at 13.50 and 11.89 points, respectively, indicating that the predicted masks improve in both target coverage and boundary accuracy.
Our pipeline leads Sa2VA-8B by 10.66 points in J\&F\textsubscript{present}, and this lead widens to 12.19 points in J\&F\textsubscript{LG}.
This shows that our pipeline segments visible targets more accurately and that false positives during target absence have a smaller effect on its overall score.

\subsection{Performance on Expressions with/without Object Comparisons}
\label{sec:object-comparison-results}

Table~\ref{tab:phyref-object-comparisons} compares performance on the 5,388 PhyRef expressions that compare objects and the 17,930 that do not.
All nine MLLM baselines and all five existing RVOS methods degrade on expressions with comparisons under both J\&F\textsubscript{all} and J\&F\textsubscript{LG}.
The decrease is larger for the MLLM baselines, with 5.90 points in J\&F\textsubscript{all} on average, compared with 3.97 points for the existing RVOS methods.
The drops in J\&F\textsubscript{LG} are similar at 5.68 and 3.90 points, respectively.
This suggests that identifying a target by comparing its behavior with another object remains challenging for both groups, even after accounting for target visibility.

\begin{table}[!t]
  \captionsetup{position=top}
  \centering
  \caption{\textbf{Segmentation performance on PhyRef expressions with and without object comparisons.} Scores are averaged over expressions within each subset and then over the nine baselines or five existing RVOS methods.}
  \label{tab:phyref-object-comparisons}
  \footnotesize
  \setlength{\tabcolsep}{1.2pt}
  \begin{tabular*}{\columnwidth}{@{\extracolsep{\fill}}lccccc@{}}
    \toprule
    Method & Metric & \shortstack{Without\\(17,930)} & \shortstack{With\\(5,388)} & \shortstack{Mean\\drop} & \shortstack{Methods\\with a drop} \\
    \midrule
    MLLM baselines & J\&F\textsubscript{all} & 43.61 & 37.71 & 5.90 & 9/9 \\
                    & J\&F\textsubscript{LG}        & 41.33 & 35.65 & 5.68 & 9/9 \\
    \midrule
    RVOS methods   & J\&F\textsubscript{all} & 28.99 & 25.02 & 3.97 & 5/5 \\
                   & J\&F\textsubscript{LG}        & 27.80 & 23.90 & 3.90 & 5/5 \\
    \bottomrule
  \end{tabular*}
\end{table}

\section{Conclusion}
\label{sec:conclusion}

We introduced \textbf{PhyRef}, a benchmark that extends RVOS to physical interactions and identify interactive objects following specific physics laws in a video.
To construct PhyRef, we developed a semi-automated annotation pipeline that drafts expressions and verifies their target assignments against video frames and instance masks, with human review of unresolved cases.
To bridge the deficiency of the all-frame J\&F metric, we introduced Localization-Guided J\&F (LG-J\&F), which weights correct empty predictions by segmentation accuracy on visible targets.
Furthermore, we proposed Patchwise Temporal-Mean Reference (PTMR), a training-free inference strategy that identifies targets by contrasting an MLLM's predictions under the original video features and a reference constructed using the temporal mean at each patch location.
Experiments on \textbf{PhyRef} showed that PTMR improved both metrics across various MLLMs, providing a baseline for future work on physics-centric referring video object segmentation (P-RVOS).

\section*{LLM Usage Statement}

We used MLLMs to screen abnormal scenes and generate referring expression annotations for the construction of PhyRef, with all samples manually reviewed and corrected. In addition, we used LLMs as translation tools to support English writing and LaTeX formatting, and we used GPT Codex to assist with code implementation.

{
    \small
    \bibliographystyle{ieeenat_fullname}
    \bibliography{main}

@misc{bai2025qwen25vltechnicalreport,
      title={Qwen2.5-VL Technical Report}, 
      author={Shuai Bai and Keqin Chen and Xuejing Liu and Jialin Wang and Wenbin Ge and Sibo Song and Kai Dang and Peng Wang and Shijie Wang and Jun Tang and Humen Zhong and Yuanzhi Zhu and Mingkun Yang and Zhaohai Li and Jianqiang Wan and Pengfei Wang and Wei Ding and Zheren Fu and Yiheng Xu and Jiabo Ye and Xi Zhang and Tianbao Xie and Zesen Cheng and Hang Zhang and Zhibo Yang and Haiyang Xu and Junyang Lin},
      year={2025},
      eprint={2502.13923},
      archivePrefix={arXiv},
      primaryClass={cs.CV},
      url={https://arxiv.org/abs/2502.13923}, 
}

@inproceedings{yu2026minicpm,
  title={Minicpm-v 4.5: Cooking efficient mllms via architecture, data, and training recipe},
  author={Yu, Tianyu and Wang, Zefan and Wang, Chongyi and Huang, Fuwei and Ma, Wenshuo and He, Zhihui and Cai, Tianchi and Chen, Weize and Huang, Yuxiang and Zhao, Ranchi and others},
  booktitle={Proceedings of the IEEE/CVF Conference on Computer Vision and Pattern Recognition},
  pages={11704--11715},
  year={2026}
}

@article{team2026gemma,
  title={Gemma 4 technical report},
  author={Team, Gemma and Abd, Sherif El and Aggarwal, Vaibhav and Algayres, Robin and Andreev, Alek and Bachem, Olivier and Ballantyne, Ian and Brick, Cormac and C{\u{a}}rbune, Victor and Casbon, Michelle and others},
  journal={arXiv preprint arXiv:2607.02770},
  year={2026}
}

@article{hong2025glm,
  title={Glm-4.5 v and glm-4.1 v-thinking: Towards versatile multimodal reasoning with scalable reinforcement learning},
  author={Hong, Wenyi and Yu, Wenmeng and Gu, Xiaotao and Wang, Guo and Gan, Guobing and Tang, Haomiao and Cheng, Jiale and Qi, Ji and Ji, Junhui and Pan, Lihang and others},
  journal={arXiv preprint arXiv:2507.01006},
  year={2025}
}

@article{lu2025ovis2,
  title={Ovis2. 5 technical report},
  author={Lu, Shiyin and Li, Yang and Xia, Yu and Hu, Yuwei and Zhao, Shanshan and Ma, Yanqing and Wei, Zhichao and Li, Yinglun and Duan, Lunhao and Zhao, Jianshan and others},
  journal={arXiv preprint arXiv:2508.11737},
  year={2025}
}

@article{wang2025internvl3,
  title={Internvl3. 5: Advancing open-source multimodal models in versatility, reasoning, and efficiency},
  author={Wang, Weiyun and Gao, Zhangwei and Gu, Lixin and Pu, Hengjun and Cui, Long and Wei, Xingguang and Liu, Zhaoyang and Jing, Linglin and Ye, Shenglong and Shao, Jie and others},
  journal={arXiv preprint arXiv:2508.18265},
  year={2025}
}

@article{an2026llava,
  title={Llava-onevision-2: Towards next-generation perceptual intelligence},
  author={An, Xiang and Xie, Yin and Tang, Feilong and Yan, Yunyao and Tan, Huajie and Zhu, Didi and Chen, Changrui and Zhao, Xiuwei and Qin, Bin and Yang, Kaicheng and others},
  journal={arXiv preprint arXiv:2605.25979},
  year={2026}
}

@inproceedings{cuttano2025samwise,
  title={Samwise: Infusing wisdom in sam2 for text-driven video segmentation},
  author={Cuttano, Claudia and Trivigno, Gabriele and Rosi, Gabriele and Masone, Carlo and Averta, Giuseppe},
  booktitle={2025 IEEE/CVF Conference on Computer Vision and Pattern Recognition (CVPR)},
  pages={3395--3405},
  year={2025},
  organization={IEEE}
}

@article{zhou2026physinone,
  title={Physinone: Visual physics learning and reasoning in one suite},
  author={Zhou, Siyuan and Wang, Hejun and Cheng, Hu and Li, Jinxi and Wang, Dongsheng and Jiang, Junwei and Jin, Yixiao and Huang, Jiayue and Mao, Shiwei and Liu, Shangjia and others},
  journal={arXiv preprint arXiv:2604.09415},
  year={2026}
}

@inproceedings{ding2023mevis,
  title={Mevis: A large-scale benchmark for video segmentation with motion expressions},
  author={Ding, Henghui and Liu, Chang and He, Shuting and Jiang, Xudong and Loy, Chen Change},
  booktitle={2023 IEEE/CVF International Conference on Computer Vision (ICCV)},
  pages={2694--2703},
  year={2023},
  organization={IEEE}
}

@inproceedings{deng2025motion,
  title={Motion-grounded video reasoning: Understanding and perceiving motion at pixel level},
  author={Deng, Andong and Chen, Tongjia and Yu, Shoubin and Yang, Taojiannan and Spencer, Lincoln and Tian, Yapeng and Mian, Ajmal Saeed and Bansal, Mohit and Chen, Chen},
  booktitle={2025 IEEE/CVF Conference on Computer Vision and Pattern Recognition (CVPR)},
  pages={8625--8636},
  year={2025},
  organization={IEEE}
}

@inproceedings{jin2026interrvos,
  title={Interrvos: Interaction-aware referring video object segmentation},
  author={Jin, Woojeong and Kim, Seongchan and Lee, Jaeho and Kim, Seungryong},
  booktitle={Proceedings of the IEEE/CVF Conference on Computer Vision and Pattern Recognition},
  pages={10367--10376},
  year={2026}
}

@inproceedings{seo2020urvos,
  title={Urvos: Unified referring video object segmentation network with a large-scale benchmark},
  author={Seo, Seonguk and Lee, Joon-Young and Han, Bohyung},
  booktitle={European conference on computer vision},
  pages={208--223},
  year={2020},
  organization={Springer}
}

@article{ding2025mevis,
  title={MeViS: A multi-modal dataset for referring motion expression video segmentation},
  author={Ding, Henghui and Liu, Chang and He, Shuting and Ying, Kaining and Jiang, Xudong and Loy, Chen Change and Jiang, Yu-Gang},
  journal={IEEE Transactions on Pattern Analysis and Machine Intelligence},
  year={2025},
  publisher={IEEE}
}

@inproceedings{liang2026long,
  title={Long-rvos: A comprehensive benchmark for long-term referring video object segmentation},
  author={Liang, Tianming and Jiang, Haichao and Yang, Yuting and Tan, Chaolei and Li, Shuai and Zheng, Wei-Shi and Hu, Jian-Fang},
  booktitle={Proceedings of the IEEE/CVF Conference on Computer Vision and Pattern Recognition},
  pages={39497--39507},
  year={2026}
}

@inproceedings{khoreva2018video,
  title={Video object segmentation with language referring expressions},
  author={Khoreva, Anna and Rohrbach, Anna and Schiele, Bernt},
  booktitle={Asian conference on computer vision},
  pages={123--141},
  year={2018},
  organization={Springer}
}

@inproceedings{yan2024visa,
  title={Visa: Reasoning video object segmentation via large language models},
  author={Yan, Cilin and Wang, Haochen and Yan, Shilin and Jiang, Xiaolong and Hu, Yao and Kang, Guoliang and Xie, Weidi and Gavves, Efstratios},
  booktitle={European Conference on Computer Vision},
  pages={98--115},
  year={2024},
  organization={Springer}
}

@article{peng2026mavis,
  title={MAViS: A Multi-Agent Approach for Training-Free Referring Video Object Segmentation},
  author={Peng, Tai and Chen, Chu-Song},
  journal={IEEE Transactions on Consumer Electronics},
  year={2026},
  publisher={IEEE}
}

@article{bai2025qwen3,
  title={Qwen3-vl technical report},
  author={Bai, Shuai and Cai, Yuxuan and Chen, Ruizhe and Chen, Keqin and Chen, Xionghui and Cheng, Zesen and Deng, Lianghao and Ding, Wei and Gao, Chang and Ge, Chunjiang and others},
  journal={arXiv preprint arXiv:2511.21631},
  year={2025}
}

@inproceedings{ravi2025sam,
  title={Sam 2: Segment anything in images and videos},
  author={Ravi, Nikhila and Gabeur, Valentin and Hu, Yuan-Ting and Hu, Ronghang and Ryali, Chaitanya and Ma, Tengyu and Khedr, Haitham and R{\"a}dle, Roman and Rolland, Chloe and Gustafson, Laura and others},
  booktitle={International Conference on Learning Representations},
  volume={2025},
  pages={28085--28128},
  year={2025}
}

@inproceedings{wu2022language,
  title={Language as queries for referring video object segmentation},
  author={Wu, Jiannan and Jiang, Yi and Sun, Peize and Yuan, Zehuan and Luo, Ping},
  booktitle={2022 IEEE/CVF Conference on Computer Vision and Pattern Recognition (CVPR)},
  pages={4964--4974},
  year={2022},
  organization={IEEE}
}

@inproceedings{athar2025vicas,
  title={Vicas: A dataset for combining holistic and pixel-level video understanding using captions with grounded segmentation},
  author={Athar, Ali and Deng, Xueqing and Chen, Liang-Chieh},
  booktitle={2025 IEEE/CVF Conference on Computer Vision and Pattern Recognition (CVPR)},
  pages={19023--19035},
  year={2025},
  organization={IEEE}
}

@article{yuan2025sa2va,
  title={Sa2va: Marrying sam2 with llava for dense grounded understanding of images and videos},
  author={Yuan, Haobo and Li, Xiangtai and Zhang, Tao and Sun, Yueyi and Huang, Zilong and Xu, Shilin and Ji, Shunping and Tong, Yunhai and Qi, Lu and Feng, Jiashi and others},
  journal={arXiv preprint arXiv:2501.04001},
  year={2025}
}

@inproceedings{botach2022end,
  title={End-to-end referring video object segmentation with multimodal transformers},
  author={Botach, Adam and Zheltonozhskii, Evgenii and Baskin, Chaim},
  booktitle={2022 IEEE/CVF Conference on Computer Vision and Pattern Recognition (CVPR)},
  pages={4975--4985},
  year={2022},
  organization={IEEE}
}

@article{miao2024temporally,
  title={Temporally consistent referring video object segmentation with hybrid memory},
  author={Miao, Bo and Bennamoun, Mohammed and Gao, Yongsheng and Shah, Mubarak and Mian, Ajmal},
  journal={IEEE Transactions on Circuits and Systems for Video Technology},
  volume={34},
  number={11},
  pages={11373--11385},
  year={2024},
  publisher={IEEE}
}

@inproceedings{liang2025referdino,
  title={Referdino: Referring video object segmentation with visual grounding foundations},
  author={Liang, Tianming and Lin, Kun-Yu and Tan, Chaolei and Zhang, Jianguo and Zheng, Wei-Shi and Hu, Jian-Fang},
  booktitle={2025 IEEE/CVF International Conference on Computer Vision (ICCV)},
  pages={20009--20019},
  year={2025},
  organization={IEEE}
}

@article{bellver2023closer,
  title={A closer look at referring expressions for video object segmentation},
  author={Bellver, Miriam and Ventura, Carles and Silberer, Carina and Kazakos, Ioannis and Torres, Jordi and Giro-i-Nieto, Xavier},
  journal={Multimedia Tools and Applications},
  volume={82},
  number={3},
  pages={4419--4438},
  year={2023},
  publisher={Springer}
}

@inproceedings{gavrilyuk2018actor,
  title={Actor and action video segmentation from a sentence},
  author={Gavrilyuk, Kirill and Ghodrati, Amir and Li, Zhenyang and Snoek, Cees GM},
  booktitle={2018 IEEE/CVF conference on computer vision and pattern recognition},
  pages={5958--5966},
  year={2018},
  organization={IEEE}
}

@inproceedings{wu2023onlinerefer,
  title={Onlinerefer: A simple online baseline for referring video object segmentation},
  author={Wu, Dongming and Wang, Tiancai and Zhang, Yuang and Zhang, Xiangyu and Shen, Jianbing},
  booktitle={2023 IEEE/CVF International Conference on Computer Vision (ICCV)},
  pages={2749--2758},
  year={2023},
  organization={IEEE}
}

@inproceedings{pan2025semantic,
  title={Semantic and sequential alignment for referring video object segmentation},
  author={Pan, Feiyu and Fang, Hao and Li, Fangkai and Xu, Yanyu and Li, Yawei and Benini, Luca and Lu, Xiankai},
  booktitle={2025 IEEE/CVF Conference on Computer Vision and Pattern Recognition (CVPR)},
  pages={19067--19076},
  year={2025},
  organization={IEEE}
}

@inproceedings{ding2022language,
  title={Language-bridged spatial-temporal interaction for referring video object segmentation},
  author={Ding, Zihan and Hui, Tianrui and Huang, Junshi and Wei, Xiaoming and Han, Jizhong and Liu, Si},
  booktitle={2022 IEEE/CVF Conference on Computer Vision and Pattern Recognition (CVPR)},
  pages={4954--4963},
  year={2022},
  organization={IEEE}
}

@article{bai2024one,
  title={One token to seg them all: Language instructed reasoning segmentation in videos},
  author={Bai, Zechen and He, Tong and Mei, Haiyang and Wang, Pichao and Gao, Ziteng and Chen, Joya and Liu, Lei and Zhang, Zheng and Shou, Mike Z},
  journal={Advances in Neural Information Processing Systems},
  volume={37},
  pages={6833--6859},
  year={2024}
}

@inproceedings{lin2025glus,
  title={Glus: Global-local reasoning unified into a single large language model for video segmentation},
  author={Lin, Lang and Yu, Xueyang and Pang, Ziqi and Wang, Yu-Xiong},
  booktitle={2025 IEEE/CVF Conference on Computer Vision and Pattern Recognition (CVPR)},
  pages={8658--8667},
  year={2025},
  organization={IEEE}
}

@InProceedings{Jiang_2026_CVPR,
    author    = {Jiang, Haichao and Liang, Tianming and Zheng, Wei-Shi and Hu, Jian-Fang},
    title     = {Refer-Agent: A Collaborative Multi-Agent System with Reasoning and Reflection for Referring Video Object Segmentation},
    booktitle = {Proceedings of the IEEE/CVF Conference on Computer Vision and Pattern Recognition (CVPR)},
    month     = {June},
    year      = {2026},
    pages     = {39508-39517}
}

@String(CVPR= {IEEE Conf. Comput. Vis. Pattern Recog.})

@String(ICCV= {Int. Conf. Comput. Vis.})

@String(CVPR  = {CVPR})

@String(ICCV  = {ICCV})
}

\clearpage
\setcounter{page}{1}
\renewcommand*{\thepage}{\texorpdfstring{\arabic{page}}{S\arabic{page}}}
\maketitlesupplementary
\appendix
\setcounter{table}{0}
\setcounter{figure}{0}
\renewcommand{\thetable}{\arabic{table}}
\renewcommand{\thefigure}{\arabic{figure}}
\renewcommand{\theHtable}{supp.\arabic{table}}
\renewcommand{\theHfigure}{supp.\arabic{figure}}
\makeatletter
\setlength{\@fptop}{0pt}
\setlength{\@dblfptop}{0pt}
\makeatother

\noindent\textbf{Benchmark Availability.}
To facilitate reproducible research, we will publicly release PhyRef, including its referring expressions and their corresponding target instance IDs. We will also release the evaluation protocols and code for benchmarking future physics-centric RVOS methods.

\section{Results on Additional RVOS Benchmarks}
\label{sec:supp-external}

To assess how well PTMR generalizes beyond PhyRef, we evaluate it on seven additional public RVOS benchmarks.

\noindent\textbf{Evaluation splits.}
Table~\ref{tab:supp-additional} lists the evaluation split for each benchmark. We follow the original studies in reporting validation results for ReVOS~\cite{yan2024visa} and test results for A2D-Sentences~\cite{gavrilyuk2018actor} and Long-RVOS~\cite{liang2026long}.
For InterRVOS-127K~\cite{jin2026interrvos}, we use the 10,892 expressions released with the validation videos. For MeViS v2~\cite{ding2025mevis}, we use Val$^{u}$, the validation split with publicly available ground-truth masks.
\emph{Full} denotes all 458 video--instruction pairs on ReasonVOS~\cite{bai2024one} and all 928 videos on J-HMDB-Sentences, with three annotated frames per video evaluated following Gavrilyuk et al.~\cite{gavrilyuk2018actor}.

\begin{table}[!t]
\centering
\caption{Segmentation results for Qwen3-VL-8B and SAM2.1 Large with and without PTMR. The higher J\&F on each benchmark is in bold. For A2D-Sentences and J-HMDB-Sentences, we compute J, F, and J\&F from the predicted and ground-truth masks on annotated frames.}
\label{tab:supp-additional}
\footnotesize
\setlength{\tabcolsep}{1.5pt}
\begin{tabular*}{\columnwidth}{@{\extracolsep{\fill}}llcccccc@{}}
\toprule
& & \multicolumn{3}{c}{Baseline} & \multicolumn{3}{c}{Baseline + PTMR} \\
\cmidrule(lr){3-5}\cmidrule(lr){6-8}
Benchmark & Split & J & F & J\&F & J & F & J\&F \\
\midrule
MeViS v2~\cite{ding2025mevis} & Val$^{u}$ & 51.59 & 58.98 & 55.29 & 53.42 & 60.05 & \textbf{56.74} \\
ReasonVOS~\cite{bai2024one} & Full & 60.05 & 65.47 & 62.76 & 63.66 & 69.40 & \textbf{66.53} \\
ReVOS~\cite{yan2024visa} & Val & 55.09 & 59.83 & 57.46 & 56.62 & 61.39 & \textbf{59.00} \\
InterRVOS-127K~\cite{jin2026interrvos} & Val & 62.36 & 64.99 & \textbf{63.68} & 62.01 & 64.66 & 63.33 \\
Long-RVOS~\cite{liang2026long} & Test & 57.12 & 58.89 & 58.01 & 57.76 & 59.63 & \textbf{58.69} \\
A2D-Sentences~\cite{gavrilyuk2018actor} & Test & 67.95 & 73.39 & 70.67 & 68.16 & 73.69 & \textbf{70.92} \\
J-HMDB-Sentences~\cite{gavrilyuk2018actor} & Full & 68.63 & 64.11 & 66.37 & 68.86 & 64.37 & \textbf{66.61} \\
\bottomrule
\end{tabular*}
\end{table}

\noindent\textbf{Segmentation results.}
PTMR improves J\&F on six of the seven benchmarks in Table~\ref{tab:supp-additional}. The largest gain is on ReasonVOS, where expressions can require reasoning about which object is being described. J\&F rises from 62.76 to 66.53 on ReasonVOS and from 57.46 to 59.00 on ReVOS, which also includes implicit queries. On MeViS v2, where motion distinguishes the targets, J\&F increases from 55.29 to 56.74. The baseline scores higher on InterRVOS-127K.

InterRVOS-127K and PhyRef both use interactions to identify objects. On InterRVOS-127K, where expressions distinguish actors from the targets of their actions, J\&F changes from 63.68 to 63.33 with PTMR. On PhyRef, where expressions distinguish participants by the physical changes they cause or undergo, PTMR raises J\&F from 52.40 to 54.59, as shown in Table~\ref{tab:phyref-ptmr} of the main paper. With and without PTMR, the pipeline scores lower on PhyRef than on any of the seven additional benchmarks.

\section{Inference Efficiency}
\label{sec:supp-efficiency}

\begin{figure}[!t]
\centering
\includegraphics[width=\columnwidth]{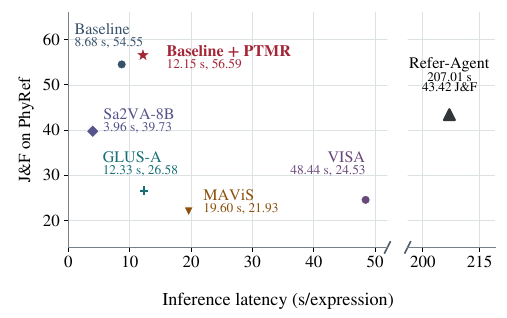}
\caption{Inference latency and J\&F on the same 1,200 expressions. Baseline denotes Qwen3-VL-8B with SAM2.1 Large. The break in the latency axis accommodates Refer-Agent.}
\label{fig:supp-efficiency}
\end{figure}

\begin{figure*}[!t]
\centering
\includegraphics[width=\textwidth]{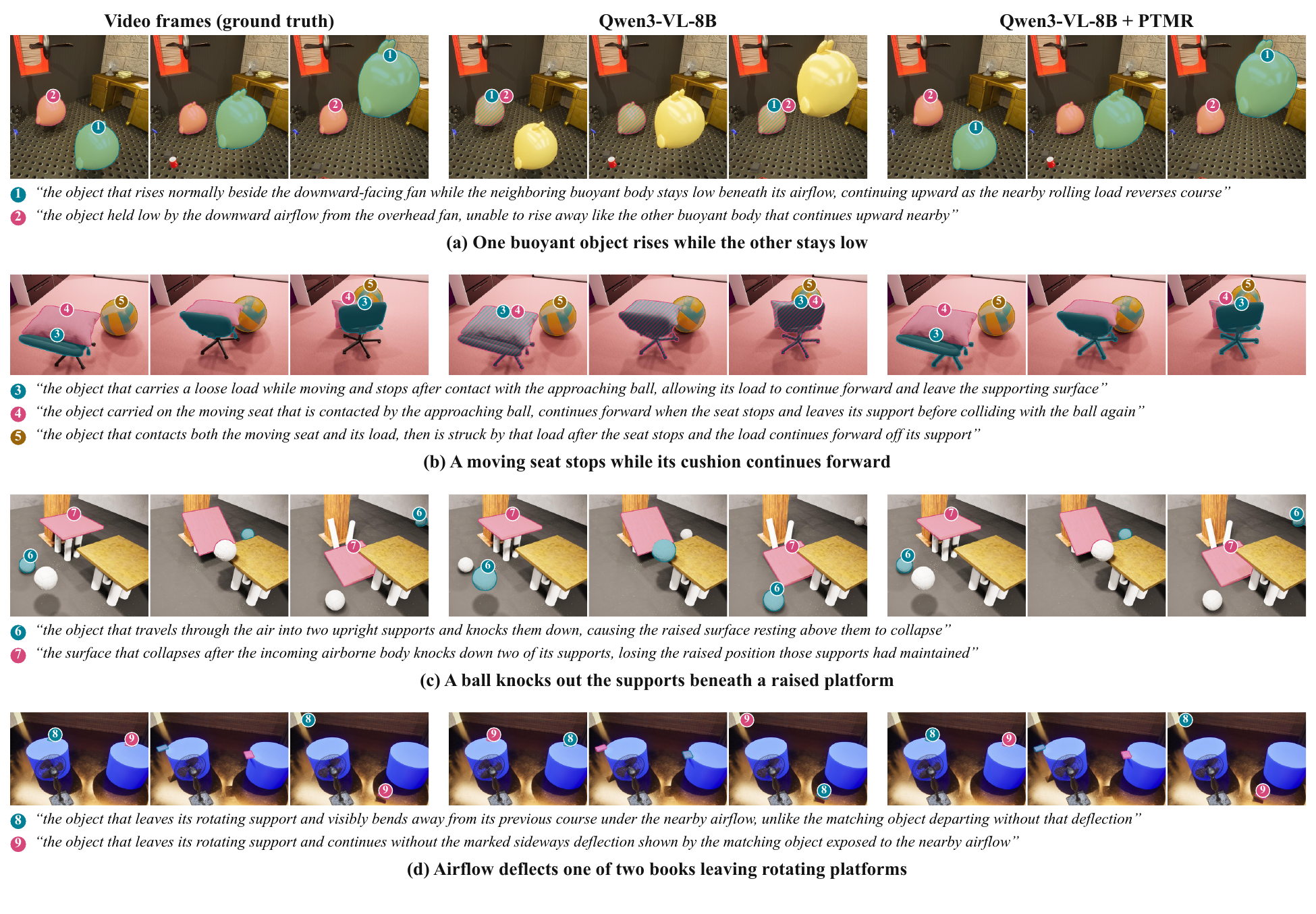}
\caption{Qualitative comparison of Qwen3-VL-8B with and without PTMR on PhyRef. Each row shows the same three frames with ground-truth masks (left), baseline predictions (middle), and predictions with PTMR (right). Each expression is evaluated separately. Matching colors and circled numbers link each expression to its mask.}
\label{fig:supp-qualitative}
\end{figure*}

\begin{table}[!t]
\centering
\caption{Inference efficiency on 1,200 PhyRef expressions. $\dagger$ indicates a lower bound on peak GPU memory because the measurements cover only part of the pipeline.}
\label{tab:supp-efficiency}
\small
\begin{tabular*}{\columnwidth}{@{\extracolsep{\fill}}lccc@{}}
\toprule
Method & \shortstack{Time\\(s/expr.) $\downarrow$} & \shortstack{Peak memory\\(GiB) $\downarrow$} & J\&F $\uparrow$ \\
\midrule
Sa2VA-8B~\cite{yuan2025sa2va} & 3.96 & 18.04 & 39.73 \\
GLUS-A~\cite{lin2025glus} & 12.33 & 14.65 & 26.58 \\
MAViS~\cite{peng2026mavis} & 19.60 & 20.49 & 21.93 \\
VISA~\cite{yan2024visa} & 48.44 & 31.40$^{\dagger}$ & 24.53 \\
Refer-Agent~\cite{Jiang_2026_CVPR} & 207.01 & 19.58$^{\dagger}$ & 43.42 \\
\midrule
Qwen3-VL-8B & 8.68 & 19.04$^{\dagger}$ & 54.55 \\
Qwen3-VL-8B + PTMR & 12.15 & 19.85$^{\dagger}$ & 56.59 \\
\bottomrule
\end{tabular*}
\end{table}

We evaluate Qwen3-VL-8B with and without PTMR alongside five other MLLM-based RVOS methods. All methods are evaluated on the same 1,200 expressions from 777 PhyRef videos. Table~\ref{tab:supp-efficiency} reports J\&F, mean inference time per expression, and peak allocated GPU memory. Figure~\ref{fig:supp-efficiency} plots J\&F against inference time. We run the Qwen3-VL-8B pipeline with and without PTMR on an NVIDIA GeForce RTX 4090 with 48 GB of memory and measure inference time from model input to mask output.

\noindent\textbf{Effect of PTMR.}
Adding PTMR raises J\&F from 54.55 to 56.59 on this subset. PTMR scores each token under both the original video features and the temporal-mean reference during target identification, increasing mean inference time from 8.68 to 12.15 seconds per expression. Peak recorded GPU memory rises from 19.04 to 19.85 GiB. These memory measurements cover the Qwen3-VL-8B stages and are lower bounds for the full pipeline.

\noindent\textbf{Comparison with other methods.}
Figure~\ref{fig:supp-efficiency} shows that our pipeline with PTMR and GLUS-A both take about 12 seconds per expression, yet our pipeline achieves a J\&F of 56.59 compared with 26.58 for GLUS-A. Our pipeline also achieves higher J\&F in less time than MAViS, VISA, and Refer-Agent. Among the five comparison methods, only Sa2VA-8B is faster, averaging 3.96 seconds per expression with a J\&F of 39.73.

\section{Qualitative Results on PhyRef}
\label{sec:supp-qualitative}

Figure~\ref{fig:supp-qualitative} compares predictions from Qwen3-VL-8B with and without PTMR in four PhyRef scenes. In Fig.~\ref{fig:supp-qualitative}~(a), one buoyant object rises beside the fan while another stays low beneath it. The baseline selects the lower object for both expressions. For expression~\ding{172}, the baseline attributes both motions to the same object, describing it as “rising upward” while it “remains low beneath the airflow.” With PTMR, the description assigns the upward motion to the larger object beside the fan and identifies the smaller one beneath it as stationary. The resulting masks distinguish the rising object~\ding{172} from the one held low~\ding{173}.

\begin{table}[!t]
\centering
\caption{RVOS inference prompt for target identification.}
\label{tab:supp-target-identification-prompt}
\fontsize{9}{10.2}\selectfont\rmfamily
\begin{tabular}{@{}p{\linewidth}@{}}
\toprule
Identify the object or objects referred to by the complete expression in this RGB video. Use their visible motion, interactions, temporal order and relations to distinguish the target from other participants. Keep all original constraints, including negation and alternatives. Describe each physical target once; include multiple targets when the expression refers to multiple objects. A supporting surface or interacting object is only a target if the expression refers to it. \\
\addlinespace[2pt]For each target, choose one supplied frame where it is clearly visible and can be accurately localized. Give a concise description of that target's appearance and position IN THAT FRAME, together with the visible temporal evidence that identifies it. The footer gives the original frame index. Do not confuse an index with the position in the sampled list. If no visible object matches, return an empty targets list. \\
\addlinespace[2pt]\textbf{Expression:} segment the lower suspended object that swings through the wider path as its elastic attachment lengthens, moving farther from the resting position than the neighboring suspended body \\
\addlinespace[2pt]\textbf{Supplied frame indices:} \texttt{[0, 2, 4, 6, 9, 11, 13, 15, 17, 19, 21, 23, 26, 28, 30, 32, 34, 36, 38, 40, 43, 45, 47, 49]} \\
\addlinespace[2pt]\textbf{Return only JSON:} \raggedright\arraybackslash\texttt{\{{\ttfamily\char34}targets{\ttfamily\char34}:\allowbreak{}[\allowbreak{}\{{\ttfamily\char34}description{\ttfamily\char34}:\allowbreak{}{\ttfamily\char34}appearance and position at the anchor frame{\ttfamily\char34},\allowbreak{}{\ttfamily\char34}anchor\_frame{\ttfamily\char34}:\allowbreak{}0,\allowbreak{}{\ttfamily\char34}evidence{\ttfamily\char34}:\allowbreak{}{\ttfamily\char34}brief observed action or relation distinguishing this target{\ttfamily\char34}\}]\}}. \\
\bottomrule
\end{tabular}
\end{table}

The collision scenes illustrate how the target depends on each object’s role. In Fig.~\ref{fig:supp-qualitative}~(b), the cushion and its seat initially move together. Their motions diverge when the seat stops and the cushion continues forward. Both responses name the cushion for expression~\ding{175}, but the baseline mask extends beyond the cushion as it leaves the seat. With PTMR, the mask follows the cushion more closely. In Fig.~\ref{fig:supp-qualitative}~(c), both methods identify the platform that collapses~\ding{178}. For the same collision, expression~\ding{177} refers to the ball that knocks down the supports. The baseline selects the other ball, while PTMR follows the one that delivers the impact.

In Fig.~\ref{fig:supp-qualitative}~(d), both books leave their rotating platforms. Their paths diverge after they leave. The airflow deflects one book sideways while the other continues along its original course. Here the baseline describes two distinct trajectories but assigns each to the wrong book. For expression~\ding{179}, it attributes the deflection to the object “on the right blue cylinder.” With PTMR, the response identifies the book on the left and describes the one on the right as falling “straight down without bending.” The final masks likewise follow the left book for the deflection and the right book for the undeflected trajectory.

\makeatletter
\setlength{\@dblfpsep}{\dblfloatsep}
\makeatother
\section{Prompts and Human Verification}
\label{sec:supp-prompts}

\subsection{Inference Prompts}
\label{sec:supp-inference-prompts}

The baseline and PTMR use the same prompts for target identification and box grounding. Tables~\ref{tab:supp-target-identification-prompt} and~\ref{tab:supp-box-grounding-prompt} illustrate the two steps using the suspended-ball example in Fig.~\ref{fig:ptmr-method} of the main paper.

\begin{table}[!t]
\centering
\caption{RVOS inference prompt for box grounding.}
\label{tab:supp-box-grounding-prompt}
\fontsize{9}{10.2}\selectfont\rmfamily
\begin{tabular}{@{}p{\linewidth}@{}}
\toprule
Locate the specified target in this unmodified RGB frame. This target description was inferred from a video; use the actual visible image to identify its spatial extent. Draw a tight box around this object only, preserving its complete visible extent and excluding nearby participants or supporting surfaces. \\
\addlinespace[2pt]\textbf{Original referring expression:} segment the lower suspended object that swings through the wider path as its elastic attachment lengthens, moving farther from the resting position than the neighboring suspended body \\
\addlinespace[2pt]\textbf{Target at this frame:} The lower suspended soccer ball on the left side, swinging through a wider arc with its elastic attachment visibly lengthening, moving farther from the resting position than the neighboring suspended body. At frame 0, it is initially at rest, but by frame 4, it has swung significantly to the left, with its shadow cast far to the left, indicating a wider path compared to the right-side ball. \\
\addlinespace[2pt]\textbf{Temporal evidence:} The left soccer ball swings farther left than the right one, and its shadow extends further, indicating a wider path. The elastic attachment appears stretched, confirming increased distance from the resting position. \\
\addlinespace[2pt]\textbf{Original frame index:} \texttt{4} \\
\addlinespace[2pt]\textbf{Return only JSON} \raggedright\arraybackslash\texttt{\{{\ttfamily\char34}bbox\_2d{\ttfamily\char34}:\allowbreak{}[\allowbreak{}x\_min,\allowbreak{}y\_min,\allowbreak{}x\_max,\allowbreak{}y\_max]\}}. Coordinates must be integers normalized to 0..1000 relative to the full image width and height,\allowbreak{} with \texttt{x\_min} \textless{} \texttt{x\_max} and \texttt{y\_min} \textless{} \texttt{y\_max}. The upper-left image corner is (0,\allowbreak{}0),\allowbreak{} lower-right is (1000,\allowbreak{}1000). \\
\bottomrule
\end{tabular}
\end{table}

\noindent\textbf{Target identification.}
Given the expression and 24 sampled frames, the MLLM identifies the ball that swings farther. With PTMR, it selects the left ball, chooses frame~4 as the anchor, and describes the motion that distinguishes it from the neighboring ball.

\noindent\textbf{Box grounding.}
The MLLM uses this description and the supporting temporal evidence, together with the original expression, to locate the ball in frame~4. It returns the bounding box \texttt{[36, 748, 222, 934]}, which the segmentation model uses to initialize the mask and propagate it in both directions.

\subsection{Annotation Prompts}
\label{sec:supp-annotation-prompts}

\noindent\textbf{Referring expression generation.}
Using the prompt in Table~\ref{tab:supp-generation-prompt}, Qwen3.8-Flash drafts referring expressions from the scene caption and assigns each expression the IDs of the objects it refers to. When several objects play the same role and all satisfy the description, the model generates one plural expression and lists their IDs together.

\noindent\textbf{Annotation review.}
Using the prompt in Table~\ref{tab:supp-review-prompt}, GPT checks whether the video frames support the described event and whether the ID-labeled masks identify all and only the objects that match the expression. It corrects the wording or target IDs when the visual evidence is clear and flags unresolved cases for human review.

\onecolumn
\noindent\begin{minipage}{\textwidth}
\captionsetup{type=table}
\centering
\caption{Dataset annotation prompt for generating referring expressions.}
\label{tab:supp-generation-prompt}
\fontsize{9}{10.2}\selectfont\rmfamily
\begin{tabular}{@{}p{\textwidth}@{}}
\toprule
Create a short list of useful referring segmentation annotations. Return JSON only. \\
\addlinespace[2pt]\textbf{Evidence and selection:} \\
\hangindent=1em\hangafter=1 \makebox[1em][l]{\textbullet}\texttt{Caption} is the narrative source. \texttt{Candidate Mapping Evidence} only maps \texttt{Caption} participants and may correct a \texttt{Caption} detail when a concrete, relevant observation establishes a contradiction; missing, unseen, unresolved, or undetected evidence does not disprove the \texttt{Caption}. Do not build a new story from measurement labels. Use source-frame intervals only to qualify candidate matching; whole-track comparisons do not establish speed at a specific interaction. \\
\hangindent=1em\hangafter=1 \makebox[1em][l]{\textbullet}Select exact \texttt{candidate\_id} values only from \texttt{Target Candidates}. Aliases only identify entities; color/material/style are weak identity clues; shared mask identity cannot provide an individual mask or independent peer comparison. Return a short visible-object category, not asset/actor/brand/color/material/style. \\
\hangindent=1em\hangafter=1 \makebox[1em][l]{\textbullet}Use \texttt{Caption} grammar, causal order, relation endpoints, and candidate-local evidence. Distinguish initiator from affected endpoint; preserve measured contact direction and ordered intermediates; do not collapse A \texttt{->} B \texttt{->} C into A \texttt{->} C. Do not turn may/might/could/possibly into definite events. If an entity cannot be mapped, skip that relation instead of substituting another object. \\
\hangindent=1em\hangafter=1 \makebox[1em][l]{\textbullet}\texttt{mounted\_component\_carrier}: select the whole carrier for carrier motion; select the component only when that component itself emits, blocks, is struck, or otherwise interacts. \\
\addlinespace[2pt]\textbf{Grouping and budget:} \\
\hangindent=1em\hangafter=1 \makebox[1em][l]{\textbullet}Within one event and interaction role, if matching participants share the described behavior and the complete expression cannot distinguish them, use one plural expression with all matching participants. Do not emit interchangeable singleton expressions. Shared category alone is not enough. If candidate-local evidence distinguishes outcomes, keep supported subsets separate and express the distinction; magnitude difference alone does not distinguish queries that both describe the same shared behavior. \\
\hangindent=1em\hangafter=1 \makebox[1em][l]{\textbullet}Return 0..\texttt{\{annotation\_limit\}} useful \texttt{Caption}-grounded annotations (the limit is 2 for SinglePhysics and 3 otherwise); this is a ceiling, not a quota. Participants must map to supplied candidates; resolver coverage is not required for every compatible \texttt{Caption} relation. Do not emit duplicate participant-ID annotations; merge useful stages for one target. Do not add a broad union that repeats separately annotated subsets; an overlapping subset needs an explicit contrasted outcome. \\
\hangindent=1em\hangafter=1 \makebox[1em][l]{\textbullet}One annotation selects one side of an interaction: do not union a cause with its affected body, a moving body with its support, or an emitter with a reflector. A single selected target may still be described through several \texttt{Caption}-linked stages. \\
\addlinespace[2pt]\textbf{Target and context exceptions:} \\
\hangindent=1em\hangafter=1 \makebox[1em][l]{\textbullet}Connectors and elastic elements are context only; a spin-producing surface is context rather than a spin target. For a springboard, elastic plate, or seesaw board, prefer a mappable external body's useful response; annotate the board only as fallback or when the \texttt{Caption} gives it a distinct physical outcome. Prefer a measured external crank-driven body over the internal transmitting member unless the component has a distinct physical outcome. \\
\hangindent=1em\hangafter=1 \makebox[1em][l]{\textbullet}Treat a balloon as a target only when the \texttt{Caption} distinguishes it through a separate outcome, comparison, collision, or deflection. Balloons sharing one payload remain lift context; do not emit an all-balloon group plus an overlapping subset for the same outcome. \\
\hangindent=1em\hangafter=1 \makebox[1em][l]{\textbullet}\texttt{scene\_relation\_evidence.optical\_path} classifies the narrative, not a measured light ray. Reflective appearance alone does not establish beam redirection. A surface that is hit, moved, detached, or shattered remains a valid physical target; a light emitter is not a substitute for a redirecting or blocking surface. \\
\addlinespace[2pt]\textbf{Multi-stage and expression:} \\
\hangindent=1em\hangafter=1 \makebox[1em][l]{\textbullet}Prefer one detailed, scene-specific expression linking multiple \texttt{Caption} stages for one target. Preserve the \texttt{Caption}'s grammatical subject and subject changes, causal order, and stage order. Use measured relations as support; replace only a stage explicitly contradicted by candidate-local evidence, and keep compatible surrounding stages. When contact produces a later visible response, use that response as the main clue rather than contact alone. \\
\hangindent=1em\hangafter=1 \makebox[1em][l]{\textbullet}Begin with a generic head such as ``segment the object that'', ``segment the objects that'', or ``segment the surface whose''. Prefer scene-specific detail over short generic role descriptions; there is no word limit, but do not pad with repetition, generic physics explanations, or unsupported events. Keep each action attached to its actual participant; preserve subject changes such as launcher \texttt{->} projectile or impactor \texttt{->} load, relative-motion reference surface, motion modes and stage order, light source vs beam, and existing attachment vs new attachment event. \\
\hangindent=1em\hangafter=1 \makebox[1em][l]{\textbullet}Use a plural head and matching plural verb for multiple participants; describe their shared physical relation rather than enumerating category names. Do not include categories, aliases, IDs, actor names, colors, resolver labels, or hidden mechanisms in the expression. State the physical relation directly; do not use may/might/possible/appears hedging; do not replace an event with initial placement. \\
\addlinespace[2pt]\textbf{Schema:} \\
\raggedright\arraybackslash\texttt{\{\char34{}events\char34{}:[\{\char34{}role\char34{}:\char34{}snake\_case\_role\char34{},\allowbreak{}\char34{}expression\char34{}:\char34{}segment the object that ...\char34{},\allowbreak{}\char34{}participants\char34{}:[\{\char34{}candidate\_id\char34{}:\char34{}exact candidate\_id\char34{},\allowbreak{}\char34{}category\char34{}:\char34{}short visible category\char34{}\}]\}]\}} \\
\addlinespace[2pt]\textbf{\texttt{Caption:}} \texttt{\{scene.get(\char39{}caption\char39{}, \char39{}\char39{})\}} \\
\textbf{\texttt{Target Candidates:}} \texttt{\{compact(targets)\}} \\
\textbf{\texttt{Context Candidates:}} \texttt{\{compact(contexts)\}} \\
\textbf{\texttt{Candidate Mapping Evidence:}} \texttt{\{compact(observations)\}} \\
\textbf{\texttt{Unavailable Caption Entities:}} \texttt{\{compact(unavailable)\}} \\
\bottomrule
\end{tabular}
\end{minipage}\par

\twocolumn[{\begin{minipage}{\textwidth}
\captionsetup{type=table}
\centering
\caption{Dataset annotation prompt for reviewing expressions and target IDs.}
\label{tab:supp-review-prompt}
\fontsize{9}{10.2}\selectfont\rmfamily
\begin{tabular}{@{}p{\textwidth}@{}}
\toprule
You are reviewing referring segmentation annotations for videos of physical interactions. Review the provided batch, up to 100 scenes at a time. For each scene, use the caption, RGB frames, numbered candidate masks, generated expressions with assigned target IDs, and prior review records if available. Preserve the original model outputs and keep reviewed outputs separate from them. \\
\addlinespace[2pt]\textbf{REVIEW EACH SCENE} \\
Review every expression, including scenes with multiple annotations. Also check no-expression scenes for missed worthwhile targets. Use the caption to understand the proposed event, RGB frames to check what is visible, masks to identify and track participants, and resolver evidence to distinguish similar candidates; resolver evidence is not a complete account of what happened. \\
\addlinespace[2pt]Check two questions separately: \\
\hangindent=1.2em\hangafter=1 \makebox[1.2em][l]{1.}Is the described event accurate? Verify participants, roles, event order, and any claimed cause or outcome. \\
\hangindent=1.2em\hangafter=1 \makebox[1.2em][l]{2.}Does the assigned mask identify exactly the object or group described? A true description attached to the wrong mask is still incorrect. \\
\addlinespace[2pt]Use frames before and after the critical moment when needed. Distinguish direct contact from passing nearby, and direct impact from movement transmitted through a support or another object. Preserve sequences: if a falling object touches a suspended load and later breaks on the floor, keep that order; do not say the suspended load shattered it. Single-frame overlap does not establish contact; a missing contact frame does not automatically invalidate an event if the surrounding sequence is clear. A caption-resolver disagreement is a reason to inspect the scene, not by itself a reason to reject the annotation. \\
\addlinespace[2pt]\textbf{REVISE THE ANNOTATIONS} \\
Keep accurate, informative expressions. When evidence is clear, correct the wording, target IDs, or both. Write natural English that identifies the target through its interaction or motion, with enough scene-specific detail to distinguish nearby candidates. Use the caption where helpful, but do not copy unsupported claims, measurement labels, actor names, candidate numbers, or color cues into the expression. \\
\addlinespace[2pt]Preserve useful event sequences for the same target. Add another expression only for an independent target, a genuine contrast, or a different role. Do not impose a minimum count, invent differences, or paraphrase the same observation to fill a quota. Use a group mask only when the expression identifies the group and every member satisfies the description. Use separate expressions and masks when roles differ: a vehicle that hits a suspended load, a second vehicle that stops short, and a hanging object that swings into a rising box are distinct targets. \\
\addlinespace[2pt]\textbf{HANDLE UNCERTAINTY} \\
Retain useful observations even when a later event is unclear. If an object clearly leaves a rotating surface but its later contact occurs off-screen, the departure can still identify it; do not guess what it hit. Mark a scene as having zero expressions only when no worthwhile target can be identified reliably, e.g. because of severe occlusion, darkness, or missing footage. \\
\addlinespace[2pt]\textbf{BATCH OUTPUT} \\
Report two groups: \\
\hangindent=1.2em\hangafter=1 \makebox[1.2em][l]{1.}Resolved from the evidence: apply the revisions and briefly identify the material corrections. \\
\hangindent=1.2em\hangafter=1 \makebox[1.2em][l]{2.}Human review required: give the scene ID, relevant candidate IDs or mask numbers, and the exact question whose answer would change the expression or mask. Provide frame indices and mask numbers, plus links only if already available. Ask about the unresolved relationship, not the whole scene. \\
\addlinespace[2pt]After human confirmation, apply the decisions and export the reviewed expressions with their corresponding masks. Verify that each exported target matches its reviewed candidate ID or group. This confirmation and export step is handled outside the model's batch output. \\
\bottomrule
\end{tabular}
\end{minipage}\par\vspace{\dbltextfloatsep}}]

\subsection{Human Verification Criteria}
\label{sec:supp-human-verification}

For cases flagged by GPT, we review the full video and the ID-labeled masks using the following four criteria.

\begin{itemize}
\item \textbf{Event accuracy.} Do the actions occur in the order described, with the stated outcome?
\item \textbf{Physical role accuracy.} Does the expression attribute each action and its effect to the correct participant?
\item \textbf{Referential clarity.} Does the wording distinguish the intended object or group from other plausible targets?
\item \textbf{Target ID accuracy and completeness.} Does every listed ID match the full expression, and is every matching object included?
\end{itemize}

For example, an expression may describe a collision accurately yet attribute the resulting motion to the object that delivered the impact. We revise ambiguous wording and vote on which target IDs match the complete expression. For a group expression, we add any missing member and remove any object that fails to match. If an overlooked participant plays a distinct role that warrants its own description, we add a separate expression with its target ID.

\end{document}